%% file: main.tex
\pdfoutput=1

\documentclass[10pt,twocolumn,letterpaper]{article}

\usepackage[pagenumbers]{wacv}

\input{preamble}

\definecolor{wacvblue}{rgb}{0.21,0.49,0.74}
\usepackage[pagebackref,breaklinks,colorlinks,allcolors=wacvblue]{hyperref}

\def\wacvPaperID{199}
\def\confName{WACV}
\def\confYear{2027}

\title{\modelName: Asymmetric Encoders for Composed Image Retrieval in Locked Spaces}

\author{ Patrick Poirson\textsuperscript{\dag} \quad
Chuong Huynh\textsuperscript{\dag} \quad
Rohan Mahadev \quad
Rui Deng \\
David Xue \quad
Hao-Yu Wu \quad 
Dmitry Kislyuk \\
\vspace{-6pt}\\
Pinterest Inc. \quad {$^\dag$~Equal contribution}\\
{\small \texttt{\{ppoirson, chuynh, rmahadev, ruideng, dxue, rexwu, dkislyuk\}@pinterest.com}}
}
\begin{document}
\maketitle

\input{sec/0_abstract}
\input{sec/1_intro}
\input{sec/2_related_works}

\input{sec/3_method}

\input{sec/4_experiments}

\input{sec/5_conclusion}
{
    \small
    \bibliography{main}
}

\input{sec/X_supplementary}

\end{document}

%% file: preamble.tex
\usepackage{booktabs}
\usepackage{tabularray}
\usepackage{multicol}
\usepackage{multirow}
\usepackage{caption}
\usepackage{graphicx}
\usepackage{listings}
\usepackage{makecell}
\usepackage[ruled,vlined]{algorithm2e}
\usepackage{bbding}
\usepackage{enumitem}
\UseTblrLibrary{booktabs}
\usepackage{wasysym}
\usepackage{xcolor}
\usepackage{adjustbox}
\usepackage{xspace}
\usepackage{cuted}
\usepackage{colortbl}
\usepackage{subcaption}

\setlist[itemize, 1]{label =\raisebox{-0.4\height}{\scalebox{1.7}{\textbullet}}}
\setlist[itemize]{noitemsep, topsep=0cm, leftmargin=0.4cm}

\newcommand{\Sref}[1]{Sec.~\ref{#1}}
\newcommand{\Eref}[1]{Eq.~(\ref{#1})}
\newcommand{\Fref}[1]{Fig.~\ref{#1}}
\newcommand{\Tref}[1]{Tab.~\ref{#1}}

\newcommand{\fst}[1]{\textbf{#1}}
\newcommand{\snd}[1]{\underline{#1}}
\newcommand{\std}[1]{{\fontsize{4}{5}\selectfont\ensuremath{\pm#1}}}

\newcommand{\inc}[1]{{\tiny{\color{gain}#1}}}
\newcommand{\dec}[1]{{\tiny{\color{lost}#1}}}
\newcommand{\best}[1]{{\color{red}#1}}
\newcommand{\sndbst}[1]{{\color{orange}#1}}

\newcommand{\ft}[1]{{#1$^\dag$}}

\newcommand{\ours}[0]{\tiny{\textit{(Ours)}}}

\newcommand\mypara[1]{\vspace{1mm}\noindent\textbf{#1}.\!}

\definecolor{mypink}{rgb}{0.95, 0.95, 1.0}
\definecolor{myorange}{HTML}{acfffc}
\definecolor{mygray}{HTML}{f0f0f0}

\input{notations}

%% file: notations.tex
\definecolor{gain}{HTML}{34a853}
\definecolor{lost}{HTML}{ea4335}
\definecolor{mygreen}{HTML}{009000}
\definecolor{midsize}{HTML}{f89b29}
\definecolor{theme_color}{rgb}{0.75, 0.22, 0.46}
\definecolor{gt}{HTML}{cc6092}

\newcommand{\modelName}{ALiCE\xspace}

%% file: sec/0_abstract.tex
\begin{abstract}
Composed Image Retrieval (CIR) searches a large image collection using a reference image and a natural-language modification, but practical systems face an asymmetric deployment constraint: documents can be encoded offline, while queries must be served online under tight latency. We propose \textbf{\modelName} (\textbf{A}symmetric \textbf{L}ocked-\textbf{i}mage \textbf{C}omposed \textbf{E}mbeddings), a framework that decouples expensive offline indexing from latency-sensitive online query encoding. \modelName fixes a strong pretrained vision encoder to define the document embedding space and learns a multimodal query encoder that maps a reference image and modification instruction into this space. Crucially, the query and document vision backbones need not match: the document index can be built once with a large encoder, while online queries are served by a substantially smaller encoder. To preserve fine-grained compositional cues in a single retrieval vector, we introduce Document-informed Attention Sliced Wasserstein Pooling (ASWP+), which combines global and distributional summaries and is initialized from precomputed document embeddings. Against BGE-VL-B/L baselines retrained with the same MegaPairs data, frozen document encoders, and training protocol, \modelName improves CIRCO mAP@5 by 7.2 points at both scales. More importantly, with the PE-Core-G document index fixed, replacing the Giant query encoder with a Tiny encoder reduces query FLOPs by more than $10\times$ while changing CIRCO mAP@5 by only 0.34 points. The same trend holds on PinPoint, including its explicit hard negatives. These results show that a strong offline document space can retain retrieval quality while the online query path remains lightweight.

\end{abstract}

%% file: sec/1_intro.tex
\section{Introduction}
\label{sec:intro}

\begin{figure}[t]
  \vspace{-10pt}
  \centering
  \includegraphics[width=\linewidth]{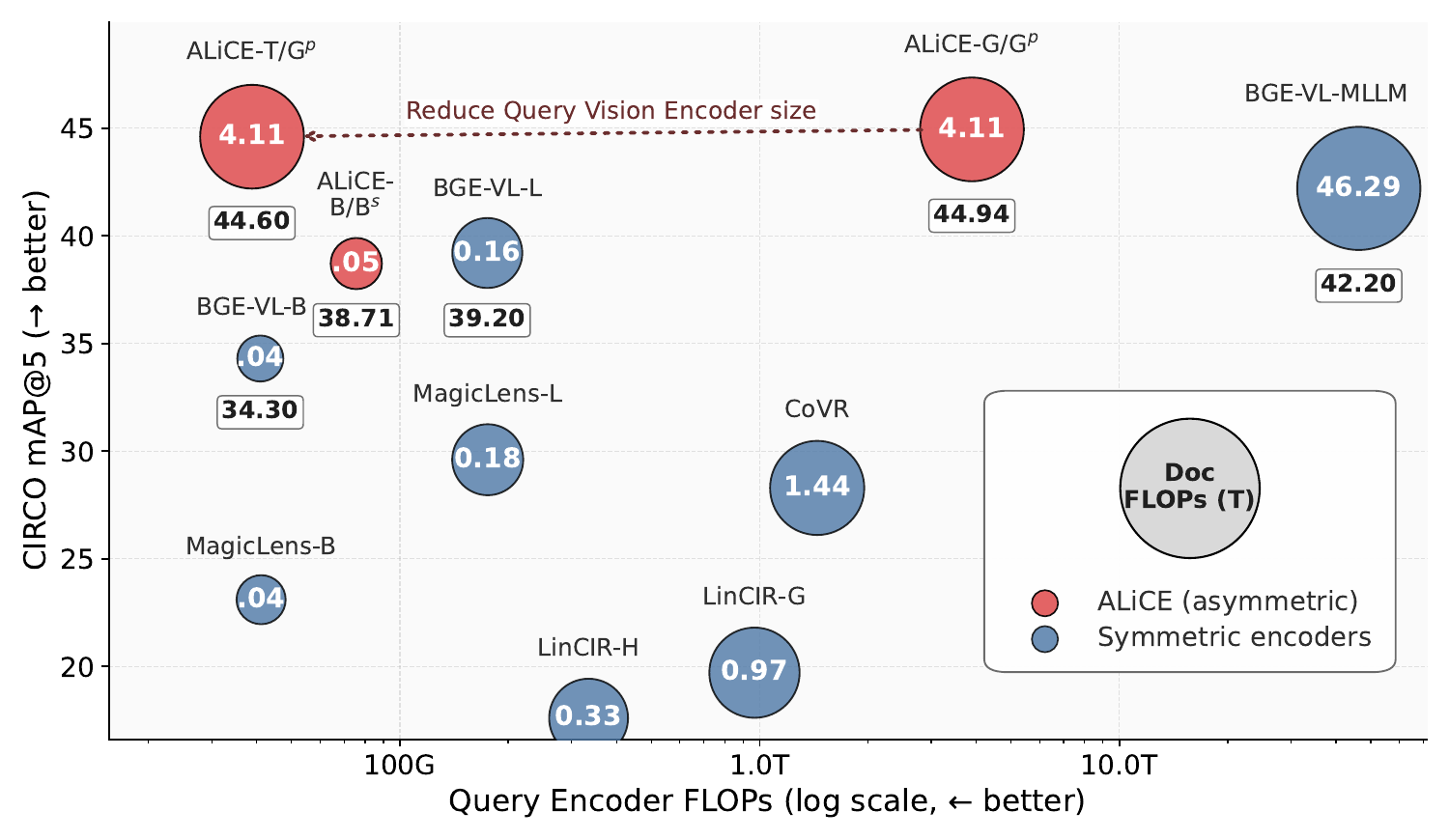}
  \vspace{-20pt}
  \caption{\textbf{Accuracy--Efficiency Trade-Off on CIRCO~\cite{baldrati2023zeroshot}.} We plot test-set mAP@5 (higher is better) against total query-encoder FLOPs per query (log scale; lower is better). Marker area and the white value inside each marker encode document-encoder compute in teraFLOPs (T), which is paid once during offline indexing; boxed values below selected markers report mAP@5. Red markers are our asymmetric \modelName models, whereas blue markers are symmetric baselines shown for broader context. In \modelName-$Q/D^f$, $Q/D$ gives the query/document vision-backbone sizes (T/B/G: Tiny/Base/Giant), and $f\in\{p,s\}$ identifies the PE and SigLIP2 families, respectively. With the PE-Core-G document encoder fixed, replacing PE-Lang-G by PE-Core-T on the query side ($G/G^p\!\rightarrow\!T/G^p$) reduces query compute by more than $10\times$ with only a 0.34-point mAP@5 decrease (44.94 to 44.60), demonstrating performance consistency under query-backbone reduction.}
  \label{fig:teaser}
  \vspace{-20pt}
\end{figure}

Composed Image Retrieval (CIR) extends traditional image retrieval~\cite{pham2024composing} into a more expressive human-computer interaction setting: instead of a single query modality, the user provides a reference image $x_{\text{q}}$ and a modification instruction $t$.
The objective is to retrieve a target image that preserves the relevant content of the reference while applying the requested edit.
CIR is a natural interface for visual search systems in e-commerce~\cite{zhu2024bringing}, fashion~\cite{goenka2022fashionvlp}, and design~\cite{deldjoo2023review}, but it also exposes a deployment tension: the document corpus is large and mostly static, whereas queries arrive online and must be served with high efficiency.

Most existing CIR ~\cite{zhou2024megapairs,collm,ventura2024covr,zhang2024magiclens} adopt a \emph{symmetric} dual-encoder paradigm, in which query and document towers are trained jointly and often share the same vision backbone.
While convenient during training, this design is misaligned with deployed retrieval systems: updating the document tower typically requires re-encoding the entire corpus. 
A common alternative is a \emph{locked-space} design~\cite{zhai2022lit}, which fixes the document encoder to define a frozen embedding space, precomputes document embeddings once, and trains only the query encoder to map into this space.
Nevertheless, many existing locked-space approaches still assume that the query and document sides must use the same vision backbone.
In practice this ties query-time cost to the (often heavy) document backbone: if the index is built with a large vision encoder, the same large encoder is then expected on the query side, directly decreasing efficiency.

We propose \modelName, a simple framework that separates offline document indexing from online query encoding. A strong pretrained vision encoder defines a fixed document embedding space, and only a multimodal query encoder is learned to map the reference image and modification instruction into this space. The query encoder fuses visual and instruction tokens, pools them into a single vector, and projects the result into the locked document space for retrieval by cosine similarity.

\mypara{Asymmetric Encoders for System-Level Efficiency} A central feature of \modelName is that the query and document vision encoders need not match. The document encoder may be large because its cost is paid once during offline indexing, while the query encoder may be small because its cost is paid for every request. This separation raises a simple question: how much can the online query encoder be reduced without sacrificing the quality of the locked retrieval space? Our experiments show that it can often be reduced substantially. With the same Giant document encoder, a Tiny query encoder reduces query-side FLOPs by more than $10\times$ while retaining nearly the same CIRCO accuracy; the trend also holds across document scales, encoder families, and the hard-negative PinPoint benchmark.

\mypara{Fidelity-Preserving Pooling for Locked-space CIR}
Locked-space CIR requires compressing a multimodal token sequence into a single vector that lands in a fixed, pre-existing image embedding space.
Simple pooling operators (\eg, mean pooling or a single special token) are efficient but can wash out fine-grained cues needed for compositional edits.
 To address this, we propose ASWP$^+$, a fidelity-preserving pooling layer inspired by Attention Sliced Wasserstein Pooling~\cite{omniret,naderializadeh2021pooling}.
ASWP$^+$ combines a global pooling branch (to improve alignment with the target embedding distribution) with a distributional summary (to retain fine-grained token geometry).
Moreover, since the target space is induced by a frozen document encoder, we further stabilize optimization by initializing the distributional pooling parameters from the precomputed document embeddings, providing a strong prior over the target distribution at the start of training.

We train \modelName exclusively on MegaPairs~\cite{zhou2024megapairs} and evaluate zero-shot on CIRCO~\cite{baldrati2023zeroshot}, CIRR~\cite{liu2021cirr}, FashionIQ~\cite{wu2021fashioniq}, and PinPoint~\cite{rohan2026pinpoint}.
Against BGE-VL baselines retrained with the same data, frozen document encoders, and protocol, \modelName improves retrieval quality while consistently preserving performance as the query vision encoder is reduced.

Our contributions can be summarized as: 
\begin{enumerate}[label=(\roman*)]
    \item \textbf{Asymmetric CIR in locked document spaces.} We introduce \modelName, which decouples a strong frozen document encoder used for offline indexing from a lightweight multimodal query encoder used for online serving.
    \item \textbf{An accuracy–efficiency scaling result.} Holding the document space and training conditions fixed, we show across backbone sizes and families that query-side vision compute can be reduced by more than $10\times$ while preserving most retrieval quality.
    \item \textbf{Fidelity-preserving pooling for locked spaces.} We introduce ASWP+, a single-vector pooling head that combines global and distributional token summaries and uses the precomputed document embeddings to initialize its distributional parameters.
\end{enumerate}

%% file: sec/2_related_works.tex
\section{Related Works}
\label{sec:related}

\mypara{Composed Image Retrieval (CIR)}
Early supervised CIR methods~\cite{vo2019composing,caselasco} learn an explicit fusion module that composes a reference image and a relative caption into a query embedding, trained on labeled triplets. Later benchmarks such as CIRR~\cite{liu2021cirr} and FashionIQ~\cite{wu2021fashioniq} emphasized more realistic edits and fine-grained attribute changes. In parallel, CLIP-style pretraining~\cite{radford2021clip} enabled zero-shot CIR methods that operate largely with frozen models. SEARLE~\cite{baldrati2023zeroshot}, Pic2Word~\cite{saito2023pic2word}, PLI~\cite{chen2023pretrainlike}, Context-I2W~\cite{tang2024context}, and LinCIR~\cite{gu2024lincir} map the reference image to pseudo-tokens or words and retrieve in a text-driven embedding space, which can under-represent image-side details needed for subtle edits. SPRC~\cite{bai2024sentence} instead introduces sentence-level prompts, while MCL~\cite{li2024improving} improves context understanding through multimodal composition learning. Other work rewrites or reasons over queries for a frozen retriever (\eg, CIReVL~\cite{karthik2024cirevl}, LDRE~\cite{yang2024ldre}, and SEIZE~\cite{yang2024semantic}), uses MLLM-based composition or embeddings~\cite{collm,jiang2024e5}, or introduces generative proxies (\eg, CompoDiff~\cite{gu2023compodiff} and IP-CIR~\cite{li2025imagine}); these approaches can improve expressiveness but often incur additional stages or higher query-time cost.

\begin{figure*}[t!]
  \centering
  \includegraphics[width=0.7\linewidth]{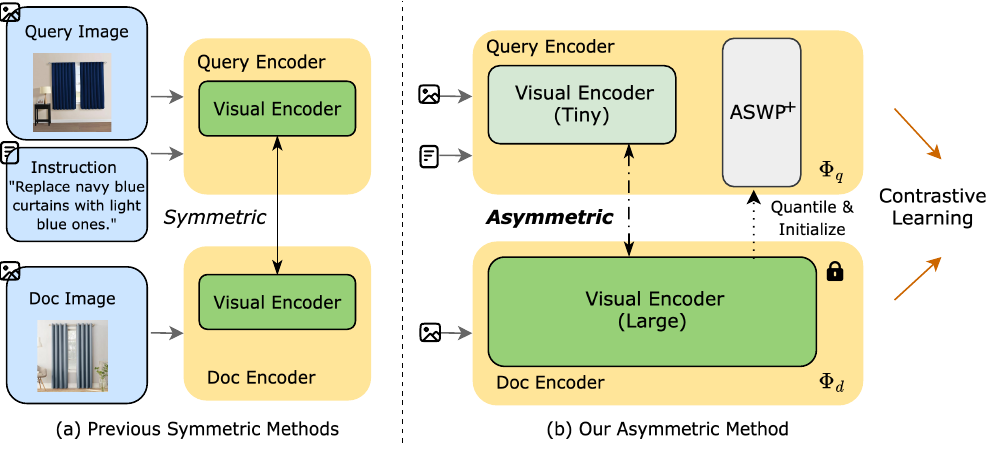}
\vspace{-5pt}
\caption{\textbf{\modelName Overview: Symmetric vs. Asymmetric Locked-Space CIR.}
(a) Prior symmetric methods use the same (trainable) vision encoder for both query and document, coupling model updates to expensive re-indexing.
(b) \modelName decouples offline indexing from online serving by freezing a strong document encoder to define a locked embedding space, while training only a lightweight query stack that maps (reference image, instruction) into this space. We pool multimodal tokens with ASWP$^+$ (doc-informed, quantile-initialized) and optimize a contrastive objective against precomputed document embeddings.}
\label{fig:main-plot}
\vspace{-10pt}
\end{figure*}

\mypara{Large-scale Synthetic Supervision for CIR}
Recent progress has been driven by large instruction-conditioned triplet corpora~\cite{gu2023compodiff,vdg,webcovr}. CoVR~\cite{webcovr} derives composed-retrieval supervision from web video captions, and CoVR-2~\cite{ventura2024covr} extends this direction with automatic data construction. MagicLens~\cite{zhang2024magiclens} mines web image co-occurrences and synthesizes open-ended instructions, while MegaPairs~\cite{zhou2024megapairs} uses retrieval-based mining and LLM/VLM annotation at larger scale to train BGE-VL retrievers. Our work is complementary: we train on MegaPairs, but focus on a different systems target. Rather than learning a new universal dual encoder that couples updates to corpus re-indexing, we learn a query composer that maps into a \emph{locked} image embedding space defined by a strong frozen document encoder.

\mypara{Locked Spaces and Parameter-Efficient Adaptation}
Locking representations has been explored as an efficient alternative to jointly training both towers. LiT~\cite{zhai2022lit} shows that freezing a pretrained image encoder and adapting the text side is effective and efficient for contrastive alignment. LoRA~\cite{hu2021lora} provides a widely used recipe for parameter-efficient transformer adaptation via low-rank updates. \modelName follows this philosophy in CIR: the document encoder is frozen to define the retrieval space, and training is concentrated on a lightweight query-side composition module.

\mypara{Asymmetric Dual Encoders for Efficient Retrieval}
Asymmetry between query and document encoders is well studied in dense \emph{text} retrieval, motivated by deployment constraints: document embeddings can be computed offline, whereas query encoding is latency critical. Prior work freezes or inherits a strong document encoder and compresses only the query encoder via distillation or pruning, enabling efficiency gains without rebuilding the index (\eg, EmbedDistill~\cite{kim2023embeddistill}, KALE~\cite{campos2023kale}, and related analyses~\cite{wang2023queryencoderdistill,lee2023backtobasics}). Image2Sentence~\cite{duimage2sentence} is the closest asymmetric CIR prior: it maps the reference image toward sentence/word representations for zero-shot composition. \modelName differs in the target system constraint: the document embeddings are already computed by a frozen image encoder, the gallery index is reused, and training studies how document, query-vision, and text/fusion capacity should be allocated under that locked target space. \modelName applies this principle under a stricter regime: with document embeddings precomputed and the index frozen, only the query composer is trained. This allows us to study capacity allocation across modules while keeping the retrieval index fixed.

\mypara{Pooling and Single-Vector Representations}
ANN-based CIR typically requires a \emph{single} embedding vector per query, making pooling a critical design choice. Simple operators (\eg, average or a special token) are efficient but can discard fine-grained cues. Learned latent-query aggregation (Set Transformer~\cite{lee2019settransformer}, Perceiver~\cite{jaegle2021perceiver},latent-attention~\cite{lee2024nvembed}) provides a more expressive single-vector alternative. Late-interaction retrievers (\eg, ColBERT~\cite{khattab2020colbert} and MetaEmbed~\cite{xiao2025metaembed}) preserve token-level matching but depart from the single-vector format for optimized ANN search, and recent work highlights limitations of aggressive compression~\cite{weller2025theoretical}. Transport-based set representations offer another route: Max-Sliced Wasserstein~\cite{deshpande2019maxsliced} learns informative linear projections, Generalized Sliced Wasserstein~\cite{kolouri2019generalized} extends the family of slicing functions, and OTKE~\cite{mialon2021trainable} learns transport-based embeddings relative to reference supports. Pooling by Sliced-Wasserstein Embedding~\cite{naderializadeh2021pooling} turns such distributional statistics into fixed-length vectors, while ASWP~\cite{omniret} adds attention-based pooling for multimodal retrieval. Since ASWP is formulated for symmetric settings, we propose ASWP$^+$ for locked-space CIR, augmenting distributional summaries with a global alignment branch and introducing a document-informed initialization to better match the frozen document embedding distribution.

%% file: sec/3_method.tex
\section{Method}
\label{sec:method}

\subsection{Problem Setup}
We consider Composed Image Retrieval (CIR) where the query consists of a reference image $x_{\text{q}}$ and a modification text $t$.
The goal is to retrieve a target image $x^\star$ from a gallery $\mathcal{D}=\{x_i\}_{i=1}^{N}$:
\begin{equation}
x^\star = \arg\max_{x_i \in \mathcal{D}} \; \cos\!\big(\Phi_\text{q}(x_\text{q}, t), \Phi_\text{d}(x_i)\big),
\end{equation}
where $\Phi_\text{q}$ is the query encoder and $\Phi_\text{d}$ is the document encoder and the cosine similarity $\cos(\mathbf{a},\mathbf{b})=\frac{\mathbf{a}\cdot\mathbf{b}}{\|\mathbf{a}\|\|\mathbf{b}\|}$ is defined  between two single embedding vectors.

\subsection{Locked-space CIR with Asymmetric Encoders}
\label{sec:asym}
Standard CIR methods use a symmetric dual-encoder where query and document vision encoders match and are trained jointly.
In contrast, \modelName adopts a \emph{locked document space} protocol with \emph{asymmetric} encoders (~\Fref{fig:main-plot}).
Offline, a frozen document encoder defines the retrieval space and produces the cached index; online, a query encoder fuses the reference image and instruction before ASWP$^+$ maps the fused tokens into a single vector for cosine-similarity retrieval.
We allow $E_\text{q} \neq E_\text{d}$, even across pretrained model families, decoupling offline indexing quality from query latency: a strong document encoder is run once over the gallery during indexing, while a smaller query vision encoder can be used for serving.

\mypara{Frozen Document Encoder (offline)}
The document encoder defines the locked retrieval space.
We use a powerful vision encoder $E_\text{d}$ with a (frozen) embedding head to produce 
document embedding vectors
$d_i = \Phi_\text{d}(x_i) \in \mathbb{R}^{D}$.
All $\{d_i\}$ are precomputed once and stored in the retrieval index.
Crucially, $E_\text{d}$ and $\Phi_\text{d}$ are never updated, so the geometry of the target space is fixed and re-indexing is avoided.

\mypara{Multimodal Query Encoder (online)}
The query encoder maps $(x_\text{q}, t)$ into the locked document space.
It consists of: (i) a frozen query vision encoder $E_\text{q}$ that outputs visual tokens, (ii) a pretrained text transformer $G$ (\eg, ModernBERT), adapted with LoRA, that fuses visual and text tokens, and (iii) a pooling/projection head that outputs a single vector in $\mathbb{R}^D$.

Let $\mathbf{V} = [\mathbf{v}_1,\dots,\mathbf{v}_m] = E_\text{q}(x_\text{q})$ be visual tokens and $\mathbf{T}=[\mathbf{t}_1,\dots,\mathbf{t}_n]$ be the instruction token embeddings.
We project visual tokens into the text hidden dimension and concatenate:
\begin{equation}
\mathbf{X}_0 = [\mathbf{W}_\text{v}\mathbf{v}_1,\dots,\mathbf{W}_\text{v}\mathbf{v}_m,\;\mathbf{t}_1,\dots,\mathbf{t}_n],\label{eq:token_concat}
\end{equation}
then fuse them with the text transformer:
\begin{equation}
\mathbf{H} = [\mathbf{h}_1,\dots,\mathbf{h}_{m+n}] = G(\mathbf{X}_0).\label{eq:encode}
\end{equation}
A pooling head (ASWP$^+$; Section~\ref{sec:aswp}) compresses $\mathbf{H}$ to a single vector in the locked document dimension:
\begin{equation}
q = \Phi_\text{q}(x_\text{q}, t) = \mathrm{Pool}(\mathbf{H})\in \mathbb{R}^{D}.\label{eq:pool}
\end{equation}

\subsection{Document-informed ASWP\texorpdfstring{$^+$}{+}}
\label{sec:aswp}
The fused multimodal encoder outputs a token sequence $\mathbf{H}$, but retrieval requires a single embedding vector.
Simple pooling (e.g., average pooling) is efficient but can wash out fine-grained cues needed for compositional edits in a locked target space.
We propose \textbf{ASWP$^+$}, a fidelity-preserving pooling layer inspired by Attention Sliced Wasserstein Pooling (ASWP)~\cite{omniret}, adapted to the asymmetric locked-document setting.

\mypara{Attention Resampling}
We first condense $\mathbf{H}$ into a fixed-size set of latent tokens using learned latent queries and cross-attention, following Set Transformer and Perceiver~\cite{lee2019settransformer,jaegle2021perceiver}:
$\mathbf{H}' = \mathrm{AttnPool}(\mathbf{H})$,
where $\mathbf{H}'$ contains a small number of latent tokens summarizing the query.

\mypara{Residual Global Pooling}
We view $\mathbf{H}'$ as samples from a distribution and compute a Sliced-Wasserstein pooling summary under multiple 1D projections with learnable slicers $\mathbf{\Theta}$ and reference points $\mathbf{R}$. 
Unlike the original ASWP formulation, which applies the same pooling mechanism symmetrically to both query and document towers, our locked-space setting requires the query representation to match a fixed document embedding space.
To improve alignment to this frozen target space, we augment the distributional SWP summary with a residual global pooling branch:
\begin{equation}
\mathbf{u}
=
\mathbf{W}_\text{proj}
\Big(
\mathrm{AvgPool}(\mathbf{H}')
+
\mathrm{LayerNorm}\big(\mathrm{SWP}(\mathbf{H}'; \mathbf{\Theta}, \mathbf{R})\big)
\Big).
\label{eq:aswpplus}
\end{equation}
where $\mathrm{AvgPool}(\cdot)$ provides a global summary that is well aligned with the target embedding distribution, and $\mathrm{SWP}(\cdot)$ provides a complementary distributional summary that preserves fine-grained token geometry.
Finally, $\mathbf{W}_{\text{proj}}$ maps the pooled representation to the dimensionality of the locked document space.
Thus, the $\mathrm{Pool}$ operator in \Eref{eq:pool} is ASWP$^+$, with $\mathbf{u}=q\in\mathbb{R}^{D}$.

\mypara{Doc-informed Initialization}
Because the frozen document encoder induces a fixed target distribution, we use the precomputed document embeddings to warm-start the SWP parameters $(\mathbf{\Theta}, \mathbf{R})$.
Algorithm~\ref{alg:doc_init} initializes random orthogonal slicers and sets the references to empirical quantiles of projected document embeddings, anchoring SWP to the locked target space at the start of training.
\begin{algorithm}[t]
\caption{Doc-informed Initialization for SWP}
\label{alg:doc_init}
\DontPrintSemicolon
\footnotesize
\KwIn{Document embeddings $\{d_i\}_{i=1}^N$, \# reference points $M$, \# projections $P$, sample size $S$, tail quantile $\rho$.}
\KwOut{Slicers $\mathbf{\Theta}\in\mathbb{R}^{D\times P}$ and reference points $\mathbf{R}\in\mathbb{R}^{M\times P}$.}
\BlankLine
\tcc{random orthogonal projections}
$\mathbf{\Theta} \leftarrow \mathrm{OrthRand}(D,P)$\;
$\mathbf{D} \leftarrow \mathrm{Sample}(\{d_i\}, S)$\;
$\mathbf{Z} \leftarrow \mathbf{D}\mathbf{\Theta}$\tcp*[f]{$\mathbf{Z}\in\mathbb{R}^{S\times P}$} \;
$\mathbf{q} \leftarrow \mathrm{Linspace}(\rho, 1-\rho, M)$\;
\For{$p\leftarrow 1$ \KwTo $P$}{
  $\mathbf{R}_{:,p} \leftarrow \mathrm{Quantile}(\mathbf{Z}_{:,p}, \mathbf{q})$\;
  $\mathbf{R}_{:,p} \leftarrow \mathrm{Sort}(\mathbf{R}_{:,p})$\;
}
\Return{$(\mathbf{\Theta},\mathbf{R})$}\;
\end{algorithm}

We initialize from cached training-set target embeddings produced by the same frozen document encoder used for indexing, without benchmark labels or test-gallery annotations; implementation settings are provided in \Sref{sec:supp_impl}.
After initialization, we jointly train $(\mathbf{\Theta}, \mathbf{R})$ together with the query-side parameters.

\subsection{Training Objective and Augmentations}
\mypara{Contrastive training with a frozen document tower}
We train only query-side parameters while keeping $\Phi_\text{d}$ frozen.
Our core objective uses contrastive learning to align each composed query with its target in the fixed document space.
Given a minibatch of $B$ paired examples, we compute embeddings
$q_i=\Phi_\text{q}(x_{\text{q},i},t_i)\in\mathbb{R}^D$ and $d_i=\Phi_\text{d}(x^+_i)\in\mathbb{R}^D$,
and define similarity logits with temperature $\tau$:
\begin{equation}
\ell_{ij} \;=\; \frac{1}{\tau}\, \cos(q_i, d_j)
\end{equation}
We optimize a standard cross-entropy (InfoNCE) objective. Following LLaVE~\cite{lan2025llave}, we apply a simple hardness emphasis on negatives:
\begin{equation}
\tilde{\ell}_{ij}
=
\ell_{ij}
+
\alpha \cdot \mathrm{stopgrad}\!\left(\tau \cdot \ell_{ij}\right)\,
\mathbf{1}_{\{j \neq i\}}.\label{eq:hardness}
\end{equation}
where $\alpha$ is a fixed scalar and $\mathrm{stopgrad}(\cdot)$ blocks gradients through the emphasis term.
This increases the softmax weight of harder negatives (higher similarity) without introducing extra gradients through the bias term.
The query$\rightarrow$document loss is:
\begin{equation}
\mathcal{L}_{q\rightarrow d}
=
-\frac{1}{B}\sum_{i=1}^B
\log
\frac{\exp(\ell_{ii})}{\sum_{j=1}^B \exp(\tilde{\ell}_{ij})}.\label{eq:loss}
\end{equation}
We also apply the symmetric document$\rightarrow$query term by swapping $q$ and $d$ and average the two directions.

\mypara{Visual Alignment Augmentation}
As an auxiliary regularizer inspired by prior work, we apply visual alignment augmentation to a part of training samples: the reference and target images are identical and the instruction is sampled from a fixed template (\eg, ``Find the same image'').
For these samples, in addition, we apply an MSE loss between $q_i$ and $d_i$ to encourage tighter alignment between the query and document embedding spaces.

%% file: sec/4_experiments.tex
\section{Experiments}
\label{sec:experiments}

\begin{table}[t]
\centering
\caption{\textbf{Zero-Shot Composed Image Retrieval on Four Test Sets.}
We report CIRCO mAP@$K$, CIRR/FashionIQ R@$K$, and PinPoint mAP@10/NegR@10 ($\downarrow$). In \modelName-$Q/D^f$, $Q/D$ are query/document sizes, and $f\in\{c,s,p\}$ denotes CLIP/SigLIP2/PE document spaces. $\dag$ marks finetuned encoders, $\diamond$ auxiliary language or generation modules, and $\ddag$ baselines retrained with our protocol. \colorbox{mygray}{Gray} rows use finetuned or different-family document encoders; only the BGE-VL-Base/Large rows marked $\ddag$ match our data, protocol, and frozen document spaces. \fst{Bold}/\snd{underline} and \best{red}/\sndbst{orange} mark groupwise top-two results. With CLIP-G documents fixed, shrinking the query from G to B/T changes CIRCO mAP@5 by at most 0.8 and PinPoint mAP@10 by at most 0.7.}
\label{tab:cir-main}
\scriptsize
\resizebox{\linewidth}{!}{
\begin{tblr}{width=1.3\linewidth,
  colspec = {@{}X[3.0,l]|X[1.5,c]X[1.5,c]|*{2}{X[1,c]}|*{2}{X[1,c]}|*{2}{X[1,c]}|*{2}{X[1,c]}},
  colsep=0pt,rowsep=1.0pt,row{3-8,13-25,36-40,45-46}={mygray}
}
\toprule
\SetCell[r=2]{l} Model
  & \SetCell[c=2]{c} Vision Encoder
  & 
  &\SetCell[c=2]{c} CIRCO (mAP)
  &
  & \SetCell[c=2]{c} CIRR (R)
  &
  & \SetCell[c=2]{c} FashionIQ (R)
  &
  & \SetCell[c=2]{c} PinPoint @ 10 \\
\midrule
  & Query  & Document & @5 & @10 & @1 & @5 & @10 & @50 & mAP & NegR$\downarrow$ \\
\midrule
CIReVL~\cite{karthik2024cirevl}$^\diamond$          & EVA-G     & CLIP-B & 14.9 & 15.4 & 23.9 & 52.5 & 28.3 & 49.4 &  6.3 & \sndbst{7.7} \\
LDRE~\cite{yang2024ldre}$^\diamond$                 & EVA-G     & CLIP-B & 18.0 & 18.3 & 25.7 & 55.1 & 24.8 & 45.6 & 8.4 &	10.7 \\
SEIZE~\cite{yang2024semantic}$^\diamond$            & EVA-G     & CLIP-B &  19.0 & 19.6 & 27.5 & 57.4 & 28.9 &49.9 & 9.6 &	\best{5.9} \\
CoLLM~\cite{collm} & \ft{CLIP-B} & \ft{CLIP-B}  & 12.9 & 13.2 & 28.6 & - & 24.8 & 45.2 & - & - \\
MagicLens~\cite{zhang2024magiclens}    & \ft{CLIP-B} & \ft{CLIP-B}        & 23.1 & 23.8 & 27.0 & 58.0 & 26.3 & 47.4 & 8.0 & 16.8 \\
BGE-VL-Base~\cite{zhou2024megapairs}        & \ft{CLIP-B}     & \ft{CLIP-B}       & 34.3 & 35.0 & 36.1 & 68.1 & 31.9 & 53.4 & 11.4 & 13.0 \\
SEARLE~\cite{baldrati2023zeroshot}        & CLIP-B     & CLIP-B        & 9.4  & 9.9  & 24.0 & 53.4 & 22.9 & 42.5 & 6.6 & 11.6 \\
BGE-VL-Base~\cite{zhou2024megapairs}$^\ddag$   & \ft{CLIP-B} & CLIP-B  & 19.1 & 19.7 & 21.8 & 56.8 & 22.3 & 42.6 & 7.3 & 10.2 \\
{\modelName}-B/B$^c$\ours & CLIP-B & CLIP-B  & \snd{26.3} & \snd{26.9} & \snd{31.0} & \fst{64.1} & \fst{25.5} & \snd{46.9} & \snd{9.4} & \fst{8.1} \\
{\modelName}-T/B$^c$\ours & PE-Core-T & CLIP-B  & \fst{26.4} & \fst{27.4} & \fst{31.3} & \snd{64.0} & \snd{25.2} & \fst{47.2} & \fst{9.7} & \snd{8.5} \\
{\modelName}-B/B$^s$\ours                          & SigLIP-B    &  SigLIP-B           & \sndbst{38.7} & \sndbst{40.0} & \sndbst{37.7} & \sndbst{69.3} & \best{39.2} & \best{60.8} & \best{15.8} & 9.3 \\
{\modelName}-T/B$^s$\ours                    & PE-Core-T     &  SigLIP-B         & \best{39.5} & \best{40.3} & \best{40.2} & \best{71.4} & \sndbst{37.8} & \sndbst{59.2} & \sndbst{14.9} & 8.6 \\
\midrule
CIReVL~\cite{karthik2024cirevl}$^\diamond$          & EVA-G     & CLIP-L & 18.6 & 19.0 & 24.6 & 52.3 & 28.6 & 48.6 & 7.4 & \best{8.2} \\
LDRE~\cite{yang2024ldre}$^\diamond$                 & EVA-G     & CLIP-L  &  23.4 &  24.0 & 26.5 & 55.6 &  28.5 & 50.5 & 7.4 & \best{8.2} \\
PLI~\cite{chen2023pretrainlike}          & \ft{CLIP-L}     & \ft{CLIP-L}         & 10.4 & 11.6 & 25.5 & 54.6 & 35.4 & 57.4 & - & - \\
E5-V~\cite{jiang2024e5}                  & CLIP-L & \ft{CLIP-L}           & 19.1 &  -    & 33.9 & 64.1 & 31.8 & 53.8 & 9.2 & 12.1 \\
CoLLM~\cite{collm}              & \ft{CLIP-L}     & \ft{CLIP-L}        & -	& - & 	34.7 &	- &	32.9 &	54.2 &	-	& - \\
MagicLens~\cite{zhang2024magiclens}    & \ft{CLIP-L}     & \ft{CLIP-L}        & 29.6 & 30.8 & 30.1 & 61.7 & 30.7 & 52.5 & 11.4 &	15.8 \\
CoVR~\cite{webcovr} & BLIP-L & BLIP-L  & 36.1 & 37.6 & 38.5 & 66.7 & 27.7 & 44.6 & 10.1 & 11.0  \\
CoVR-2~\cite{ventura2024covr} & BLIP-2 & \ft{BLIP-2}  & 35.5 & 37.4 & 43.7 & 73.6 & 38.2 & 58.4 & 13.7 & 12.0 \\
SPRC~\cite{bai2024sentence} & BLIP-2 & \ft{BLIP-2}  & 36.9 & 38.8 & \best{52.0} & \best{83.0} & \best{54.9} & \best{75.0} & 11.5 & \sndbst{8.8}  \\
BGE-VL-Large~\cite{zhou2024megapairs} & \ft{CLIP-L}     & \ft{CLIP-L}        & 39.2 & 40.2 & 38.0 & 70.3 & 34.6 & 55.2 & 13.2 & 12.6 \\
BGE-VL-MLLM~\cite{zhou2024megapairs}      & CLIP-L     & \ft{CLIP-L}       & \best{42.2} & \best{43.4} & \sndbst{46.7} & \sndbst{76.0} & 35.6 & 56.6 & \best{17.3} & 9.4 \\
Pic2Word~\cite{saito2023pic2word}        & CLIP-L     & CLIP-L         & 8.7  & 9.5  & 23.9 & 51.7 & 24.7 & 43.7 & 3.2 & 16.1\\
SEARLE~\cite{baldrati2023zeroshot}       & CLIP-L     & CLIP-L       & 11.7 & 12.7 & 24.2 & 52.5 & 25.6 & 46.2 & 8.2 & 12.8 \\
CompoDiff~\cite{gu2023compodiff}         & CLIP-L     & CLIP-L        & 12.6 & 13.4 & 18.2 & 53.1 & \fst{36.0} & 48.6 & 6.4 & \snd{9.0} \\
LinCIR~\cite{gu2024lincir}               & CLIP-L     & CLIP-L           & 12.6 & 18.5 & 25.0 & 53.3 & 26.3 & 46.5 & 8.5 & 14.8 \\
MCL~\cite{li2024improving} & CLIP-L & CLIP-L  & 22.4 & 23.7 & 26.2 & 56.8 & 20.5 & 38.6 & 9.3 & \fst{7.1} \\
BGE-VL-Large~\cite{zhou2024megapairs}$^\ddag$        & \ft{CLIP-L}     & CLIP-L  & 24.8	& 26.3 &	21.9 &	53.7 &	26.6 &	47.6 &	11.5 &	9.3  \\
Context-I2W~\cite{tang2024context} & CLIP-L & CLIP-L  & 25.4 & 26.6 & 25.6 & 55.1 & 27.8 & 48.9 & 9.7 & 10.6 \\
{\modelName}-L/L$^c$\ours        & CLIP-L     & CLIP-L  & 32.0 &	33.6 &	30.6 &	62.5 & \snd{31.1} &	\fst{52.2} & 	\fst{12.8} &	9.0  \\
{\modelName}-B/L$^c$\ours        & CLIP-B     & CLIP-L  & \snd{32.5} &	\fst{34.1} &	\snd{32.1} &	\fst{64.5} &	30.1 &	\snd{51.7} &	12.2 &	\snd{8.9}  \\
{\modelName}-T/L$^c$\ours        & PE-Core-T     & CLIP-L  &  \fst{32.8}	& \snd{33.9}	& \fst{32.8}	& \snd{64.3}	& 29.8	& \snd{51.7}	& \snd{12.4} &	9.1\\
{\modelName}-L/L$^p$\ours                               & PE-Core-L     & PE-Core-L       & 41.0 & 42.2 & 40.9 & 72.6 & \sndbst{40.8} & \sndbst{62.5} & \sndbst{16.5} & 9.3 \\ 
{\modelName}-T/L$^s$\ours                               & PE-Core-T     &    SigLIP-So       & \sndbst{41.5} & \sndbst{42.8} & 39.5 & 71.3 & 38.4 & 59.4 & 15.6 & 8.7 \\
\midrule
CIReVL~\cite{karthik2024cirevl}$^\diamond$          & EVA-G & CLIP-G & 26.8 & 27.6 & 34.7 & 64.3 & 32.2 & 52.4 & 10.0 & 9.2 \\
LDRE~\cite{yang2024ldre}$^\diamond$                 & EVA-G     & CLIP-G & 31.1 & 32.2 & 36.2 & 66.4 & 32.5 & 55.5 & 11.9 & 11.5 \\
IP-CIR~\cite{li2025imagine}$^\diamond$              & CLIP-L+G     & CLIP-G & 32.8 & 34.3 & 39.3 & 70.1 & \best{45.7} & \best{66.3} & 10.3 & 11.0 \\
LinCIR~\cite{gu2024lincir}               & CLIP-G     & CLIP-G           & 19.7 & 21.0 & 35.3 & 64.7 & \sndbst{\fst{45.1}} & \sndbst{\fst{65.7}} & - & - \\
{\modelName}-G/G$^c$\ours                             & CLIP-G     & CLIP-G  & 38.1 &	39.3 &	37.0 &	69.0 &	\snd{39.4} &	\snd{61.4} &	\fst{15.4} &	\best{\fst{8.5}} \\
{\modelName}-B/G$^c$\ours                             & CLIP-B     & CLIP-G  & \snd{38.4}	& \snd{39.9} & 	\fst{38.4} & 	\fst{71.0} &	37.4 &	59.4 &	\snd{14.8} & 	\best{\fst{8.5}} \\
{\modelName}-T/G$^c$\ours                             & PE-Core-T     & CLIP-G  & \fst{38.9}	& \fst{40.2}	& \snd{37.8}	& \snd{69.7} &	37.7 &	59.4 &	14.7 &	\best{\fst{8.5}} \\
{\modelName}-G/G$^p$\ours                             & PE-Lang-G     & PE-Core-G   & \best{44.9} & \sndbst{46.0} & \sndbst{40.3} & \best{72.5} &  41.3 & 61.7 & \best{17.4} & 10.1 \\
{\modelName}-T/G$^p$\ours                          & PE-Core-T     & PE-Core-G               & \sndbst{44.6} & \best{46.2} & \best{41.0} & \sndbst{72.4} & 38.7 & 60.1 & \sndbst{16.2} & \sndbst{9.1} \\
\bottomrule
\end{tblr}}
\vspace{-20pt}
\end{table}

We first describe training and evaluation setup. We then compare to prior works on standard CIR benchmarks in \Sref{sec:main-res}, analyze encoder asymmetry (document vs. query) in \Sref{sec:ablate-asym}, and ablate proposed modules in \Sref{sec:abl}

\mypara{Training Dataset}
We train all \modelName\ variants exclusively on MegaPairs~\cite{zhou2024megapairs}, a large-scale synthetic dataset designed for universal multimodal retrieval.
MegaPairs mines semantically related image pairs from open-domain corpora and uses vision large language models to generate multiple modification instructions for each pair, producing more than 100M distinct training instances.

\mypara{Benchmarks and Metrics}
We evaluate \modelName\ \emph{zero-shot} on four standard CIR benchmarks: CIRR~\cite{liu2021cirr}, CIRCO~\cite{baldrati2023zeroshot}, FashionIQ~\cite{wu2021fashioniq}, and PinPoint~\cite{rohan2026pinpoint}.
We use validation splits for ablations and test splits for comparisons with prior work.
CIRR contains open-domain, real-life images with human-authored edits; we report R@$K$ for $K=1,5,10$.
CIRCO uses MS-COCO~\cite{lin2014microsoft} images and, unlike CIRR, annotates multiple valid targets per query; we report mAP@$K$ for $K=5,10,50$.
FashionIQ covers fine-grained fashion edits across Dress, Top\&Tee, and Shirt; we report category-averaged R@10 and R@50.
PinPoint is a real-world benchmark with multiple valid targets, explicit hard negatives, and both single- and multi-image queries.
For consistency across methods, we evaluate only single-image queries and report mAP@10 and Negative Recall@10 (lower is better).
Additional dataset statistics and protocol details are provided in \Sref{sec:supp_benchmarks}.

\mypara{Implementation Details}
Full architecture, feature-caching, optimization, augmentation, and hardware settings are provided in \Sref{sec:supp_impl}.

\begin{figure*}[t!]
  \centering
  \includegraphics[width=\linewidth]{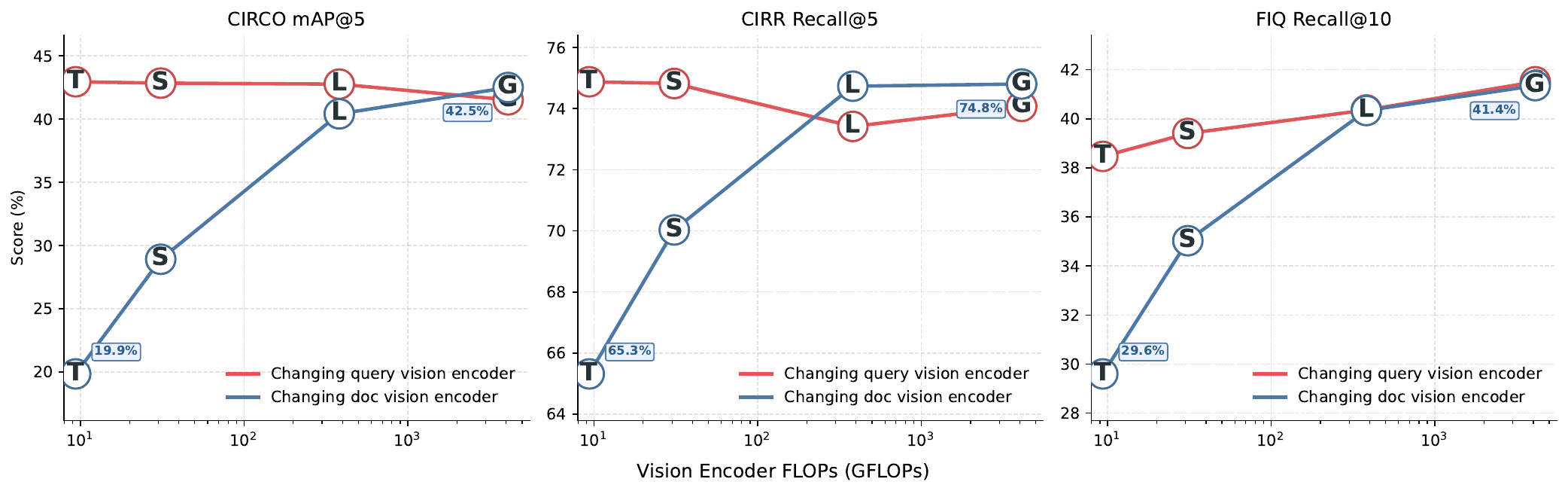}
  \vspace{-20pt}
  \caption{\textbf{Effect of Query and Document Vision-Backbone Scaling.} Each panel reports the mean over three runs against per-image vision-encoder FLOPs (log scale) for CIRCO validation mAP@5, CIRR validation recall at 5 (R@5), and FashionIQ test recall at 10 (R@10); scores are percentages. T, S, L, and G denote Tiny, Small, Large, and Giant PE encoders. \textcolor{red}{Red} curves vary the query encoder $E_q$ with the document encoder fixed to PE-Core-G, whereas \textcolor{blue}{blue} curves vary the document encoder $E_d$ with the query encoder fixed to PE-Lang-G. Endpoint annotations give the corresponding scores. Scaling $E_d$ from PE-Core-T to PE-Core-G raises CIRCO mAP@5 from 19.9 to 42.5, while changing $E_q$ produces substantially smaller variation, supporting large offline document encoders paired with lightweight online query encoders.}
  \label{fig:encoder_ablation}
\end{figure*}

\begin{table*}[t]
    \centering
    \caption{\textbf{Effect of Asymmetric Query and Document Vision Encoders.} We report mean$\pm$standard deviation over three runs on the CIRCO and CIRR validation sets and the FashionIQ (FIQ) test set, using mAP@5, recall at 5 (R@5), and recall at 10 (R@10), respectively. (a) uses matched query/document backbones; (b) varies the document encoder with PE-Lang-G fixed on the query side; and (c) varies the query encoder with PE-Core-G fixed on the document side. \colorbox{myorange}{Cyan} rows mark matched encoders; \fst{bold} and \snd{underlined} values are the best and second-best results within each encoder family. Replacing PE-Core-T by PE-Core-G on the document side improves CIRCO mAP@5 from $19.9\pm0.47$ to $42.5\pm0.83$, whereas with PE-Core-G documents, Tiny and Giant query encoders perform similarly ($42.9\pm0.22$ versus $41.5\pm0.35$), showing that document-space quality dominates query-backbone size.}
    \label{tab:enc-match}
    \vspace{-5pt}
    
    \scriptsize
    \begin{subtable}[t]{0.28\linewidth}\centering
        \caption{Symmetric Vision Encoder}
        \label{tab:sym-enc}
        \resizebox{\linewidth}{!}{\begin{tblr}{
          width=1.2\linewidth,
          colspec = {@{}X[2,l]|*{3}{X[1,c]}}, 
          stretch=0.5,
          colsep=2pt
        }
            \toprule
            \SetCell[r=2]{l} Vision Encoder
              & CIRCO & CIRR & FIQ \\
            \cmidrule(lr){2-2}\cmidrule(lr){3-3}\cmidrule(lr){4-4}
              & mAP@5 & R@5 & R@10 \\
            \midrule
            PE-Core-G & \fst{41.5\std{0.35}} & \snd{74.1\std{0.24}} & \fst{41.5\std{0.18}} \\
            PE-Core-L & \snd{40.9\std{0.47}} & \fst{74.3\std{0.17}} & \snd{40.9\std{0.05}} \\
            PE-Core-S & 28.5\std{0.68} & 70.3\std{0.52} & 34.2\std{0.46} \\
            PE-Core-T & 19.7\std{0.83} & 64.8\std{0.49} & 28.5\std{0.18} \\
            \midrule
            SigLIP2-G & \snd{38.5\std{0.70}} & \snd{72.9\std{0.27}} & \fst{41.5\std{0.26}} \\
            SigLIP2-So & \fst{38.9\std{0.56}} & 72.2\std{0.18} & \snd{40.6\std{0.10}} \\
            SigLIP2-B & 38.5\std{0.75} & \fst{73.3\std{0.23}} & 39.9\std{0.43} \\
            \bottomrule
        \end{tblr}}
    \end{subtable}
    \begin{subtable}[t]{0.35\linewidth}\centering
    \caption{Changing the Document Vision Encoder}
    \label{tab:enc-doc}
    \resizebox{\linewidth}{!}{\begin{tblr}{
      width=1.2\linewidth,
      colspec = {@{}X[1.5,c]|X[1.5,c]|*{3}{X[1.2,c]}}, 
      row{7} = {bg=myorange},
      cell{7}{2} = {bg=white},
      stretch=0.5pt, colsep=1pt
    }
        \toprule
        \SetCell[c=2]{c} Vision Encoder &
        & \SetCell[r=2]{c}{CIRCO \\ mAP@5} 
          & \SetCell[r=2]{c}{CIRR \\ R@5}  
          & \SetCell[r=2]{c}{FIQ \\ R@10} \\
          \hline
        Doc & Query  &  & \\
        \midrule
        PE-Core-G & \SetCell[r=4]{c}PE-Lang-G  & \fst{42.5\std{0.83}} & \fst{74.8\std{0.12}} & \fst{41.4\std{0.30}} \\
        PE-Core-L & & \snd{40.4\std{0.19}} & \snd{74.7\std{0.13}} & \snd{40.3\std{0.47}} \\
        PE-Core-S & & 28.9\std{1.06} & 70.0\std{0.26} & 35.0\std{0.19} \\
        PE-Core-T & & 19.9\std{0.47} & 65.3\std{0.29} & 29.6\std{0.54} \\
        \midrule
        SigLIP2-G & \SetCell[r=3]{c}SigLIP2-G & \snd{38.5\std{0.70}} & \snd{72.9\std{0.27}} & \fst{41.5\std{0.26}} \\
        SigLIP2-So & & \fst{39.2\std{0.97}} & 72.3\std{0.74} & 40.3\std{0.21} \\
        SigLIP2-B & & 38.4\std{0.55} & \fst{73.6\std{0.37}} & \snd{40.6\std{0.24}} \\
        \bottomrule
    \end{tblr}}
    \end{subtable}
    \begin{subtable}[t]{0.35\linewidth}\centering
    \caption{Changing the Query Vision Encoder}
    \label{tab:enc-query}
    \resizebox{\linewidth}{!}{\begin{tblr}{
      width=1.2\linewidth,
      colspec = {@{}X[1.5,c]|X[2,c]|*{3}{X[1.2,c]}}, stretch=0.5pt, colsep=1pt,
      row{3} = {bg=myorange},
      cell{3}{1} = {bg=white},
    }
        \toprule
        \SetCell[c=2]{c} Vision Encoder 
        &
        & \SetCell[r=2]{c}{CIRCO \\ mAP@5} 
          & \SetCell[r=2]{c}{CIRR \\ R@5}  
          & \SetCell[r=2]{c}{FIQ \\ R@10} \\
          \hline
        Doc & Query  &  & \\
        \midrule
        \SetCell[r=7]{c}PE-Core-G & PE-Core-G & 41.5\std{0.35} & 74.1\std{0.24} & \fst{41.5\std{0.18}} \\
        & PE-Core-L & 42.8\std{1.10} & 73.4\std{0.60} & \snd{40.4\std{1.05}} \\
        & PE-Core-S & \snd{42.8\std{0.65}} & \snd{74.8\std{0.28}} & 39.4\std{0.57} \\
        & PE-Core-T & \fst{42.9\std{0.22}} & \fst{74.9\std{0.38}} & 38.5\std{0.46} \\
        \midrule
        & SigLIP2-G & \fst{43.0\std{0.17}} & \snd{74.4\std{0.16}} & 40.2\std{0.74} \\
        & SigLIP2-So & 41.7\std{0.43} & 74.2\std{0.14} & \fst{41.2\std{0.15}} \\
        & SigLIP2-B & \snd{41.8\std{0.91}} & \fst{74.5\std{0.05}} & \snd{40.9\std{0.34}} \\
        \bottomrule
    \end{tblr}}
    \end{subtable}
    
    \vspace{-10pt}

\end{table*}

\subsection{Comparison with Prior Work and Query-Encoder Scaling}
\label{sec:main-res}
\Tref{tab:cir-main} reports zero-shot results on CIRCO, CIRR, FashionIQ, and PinPoint. We separate controlled comparisons from broader performance references because changing the training data, auxiliary modules, or document encoder changes the retrieval system and can obscure the effect of query-backbone size.

\mypara{Controlled Comparison with BGE-VL}
The directly comparable prior methods are BGE-VL-B and BGE-VL-L retrained with our protocol ($^\ddag$)~\cite{zhou2024megapairs}. They use the same MegaPairs training data and the same frozen CLIP-B or CLIP-L document encoder as the corresponding \modelName variants. With CLIP-B documents, \modelName-B/B$^c$ improves over BGE-VL-B from 19.1 to 26.3 CIRCO mAP@5 and from 7.3 to 9.4 PinPoint mAP@10, while reducing NegR@10 from 10.2 to 8.1. With CLIP-L documents, \modelName-L/L$^c$ similarly improves CIRCO mAP@5 from 24.8 to 32.0 and PinPoint mAP@10 from 11.5 to 12.8. These controlled comparisons show gains without changing the frozen document space or training data.

\mypara{Consistency under Smaller Query Vision Encoders}
Our main result is the within-document-space comparison. With frozen CLIP-B documents, replacing the Base query vision encoder by PE-Core-T changes CIRCO mAP@5 from 26.3 to 26.4 and PinPoint mAP@10 from 9.4 to 9.7. With frozen CLIP-L documents, the Large, Base, and Tiny query variants obtain 32.0-32.8 CIRCO mAP@5 and 12.2-12.8 PinPoint mAP@10. The same pattern holds at the largest scale: with frozen CLIP-G documents, the Giant, Base, and Tiny query variants span only 38.1-38.9 CIRCO mAP@5 and 14.7-15.4 PinPoint mAP@10, with identical 8.5 NegR@10. In the stronger PE-Core-G document space, reducing the query backbone from PE-Lang-G to PE-Core-T retains 44.6 versus 44.9 CIRCO mAP@5 and 16.2 versus 17.4 PinPoint mAP@10, while improving NegR@10 from 10.1 to 9.1. However, the FashionIQ R@10 drop from 41.3 to 38.7 shows that accuracy preservation is dataset-dependent.

\mypara{Role of Broader Baselines}
The remaining methods provide important context for the best performance achievable under different system assumptions. Methods marked $\diamond$ use additional LLM or image-generation modules; methods with $\dag$ in the Document column finetune the document encoder and therefore require a different index; and methods based on BLIP-2 define a different document space. These choices can produce strong results: SPRC~\cite{bai2024sentence}, which uses a finetuned BLIP-2 document encoder, leads on CIRR and FashionIQ; IP-CIR~\cite{li2025imagine} uses an image-generation module and is strong on FashionIQ; and the published BGE-VL-Base, BGE-VL-Large, and BGE-VL-MLLM variants~\cite{zhou2024megapairs} finetune their document encoders and perform strongly on several benchmarks. We include these methods to represent the broader state of CIR, but not as controlled evidence for the effect of reducing the query vision encoder under a fixed frozen index.

\mypara{PinPoint}
PinPoint is especially relevant to our claim because it extends CIRCO's multiple-positive evaluation to a larger benchmark with explicit hard negatives. This enables a more diagnostic assessment of both positive retrieval and false-positive avoidance, whereas CIRCO evaluates the former without annotated negatives. The narrow PinPoint ranges across query sizes show that the consistency is not specific to CIRCO: lightweight query vision encoders largely preserve both behaviors.

\mypara{Takeaway}
The contribution supported by \Tref{tab:cir-main} is empirical rather than a claim that asymmetric encoders constitute a new architecture: under fixed document embeddings and matched training conditions, the query vision encoder can be made substantially smaller while preserving retrieval quality. \Tref{tab:supp-efficiency} quantifies the resulting online savings.

\subsection{Analysis on Asymmetric Vision Encoders}
\label{sec:ablate-asym}

\modelName decouples offline indexing from online serving, so we expect performance to be driven primarily by the frozen document encoder $E_\text{d}$, while the query vision encoder $E_\text{q}$ can be reduced for efficiency.
We test this by varying $E_\text{d}$ and $E_\text{q}$ across PE-Core/PE-Lang and SigLIP2 while keeping the rest of the query stack fixed (Fig.~\ref{fig:encoder_ablation},~\Tref{tab:enc-match}).
For every setting, we report mean$\pm$standard deviation over three runs on the CIRCO validation set (mAP@5), CIRR validation set (R@5), and FashionIQ test set (R@10).

\mypara{Symmetric Vision Encoders}
We first consider the standard \emph{symmetric} configuration, where the same vision backbone is used to encode both queries and documents.
As shown in \Tref{tab:sym-enc}, scaling the backbone generally improves retrieval accuracy.
However, the trend is not strictly monotonic across encoder families, suggesting that different pretraining recipes induce different dataset-dependent trade-offs (\eg, open-domain CIRCO/CIRR versus the fine-grained FashionIQ setting).

\mypara{Document Space Dominates Performance}
Next, we fix the query vision encoder (PE-Lang-G) and vary the document encoder (\Tref{tab:enc-doc}).
Changing the document encoder leads to large performance swings: CIRCO mAP@5 ranges from $19.9$ to $42.5$ (a 22.6-point spread), FashionIQ R@10 ranges from $29.6$ to $41.4$ (11.8 points), and CIRR R@5 ranges from $65.3$ to $74.8$ (9.5 points).
Notably, upgrading the document encoder from PE-Core-T to PE-Core-G more than doubles CIRCO performance while keeping the query model fixed.
This behavior aligns with the locked-space perspective: the document encoder $E_\text{d}$ defines the neighborhood geometry, semantic coverage, and resolution of the retrieval space, so the query encoder can only learn to align with information already represented in that frozen space.
Consequently, the approach is intentionally document-space dependent rather than encoder-family invariant; within the PE-Core family stronger document encoders improve the target space, while cross-family changes can be non-monotonic because pretraining data, objectives, and image resolution differ.
From a systems standpoint, these results motivate allocating computation to the \emph{offline} document encoder whenever possible, since it benefits all queries without increasing online latency.

\mypara{Query Encoder is Less Sensitive}
In contrast, fixing the document encoder (PE-Core-G) and varying the query encoder leads to much smaller variation~\Tref{tab:enc-query}.
Across PE-Core-G/L/S/T query backbones, CIRCO mAP@5 remains within 41.5--42.9 and CIRR R@5 within 73.4--74.9; the Tiny query encoder attains the highest mean on both metrics. FashionIQ is more sensitive to query-image detail, but PE-Core-T still retains 38.5 R@10 versus 41.5 for PE-Core-G.
This supports lightweight query-side computation, while measured serving latency remains dependent on the backbone and hardware (\Tref{tab:supp-efficiency}).

\mypara{Cross-family Asymmetry}
A potential concern is that using different pretrained vision families (\eg, PE-Core documents with SigLIP-2 queries) might require learning a difficult mapping between incompatible encoder distributions. Empirically, we do not observe a collapse in performance when swapping the query backbone across families in~\Tref{tab:enc-query}, indicating that the multimodal query encoder can learn to align query image tokens into the locked document space without requiring the query image tokens to come from the same pretrained distribution as the documents.

\subsection{Ablation Studies}
\label{sec:abl}
\begin{table}[t]
    \centering
    \caption{\textbf{Ablation Studies of Proposed Components}. Our proposed ASWP$^+$ outperforms previous ASWP in (a). The visual alignment slightly improves the performance in (b). Increasing number of references improves the retrieval scores in (c). Both AvgPool residual and document-informed initialization is important in locked-space setting in (d). [Key: \fst{Best}, \snd{Second best} in each group].}
    \label{tab:ablation}
    \vspace{-10pt}
    \scriptsize

    \begin{subtable}[t]{0.485\linewidth}\centering
        \caption{Pooling Layer}
        \label{tab:abl_pool}
        \begin{tblr}{width=\linewidth,colspec={@{}X[3,c]|X[1.5,c]X[1,c]},colsep=0pt,stretch=0pt}
            \toprule
            Pooling Layer & mAP@5 & R@5 \\
            \hline
            ASWP$^+$ & \fst{42.9} & \fst{75.3} \\
            ASWP~\cite{omniret} & 41.4  & 74.6  \\
            Latent Attention~\cite{lee2024nvembed} & \snd{42.1} & \snd{74.9} \\
            \bottomrule
        \end{tblr}
    \end{subtable}\hfill%
    \begin{subtable}[t]{0.485\linewidth}\centering
        \caption{Visual Alignment}
        \label{tab:abl_visalign}
        \begin{tblr}{width=\linewidth,colspec={@{}X[3,c]|X[1.5,c]X[1,c]},colsep=0pt,stretch=1.2pt}
            \toprule
            Visual Alignment & mAP@5 & R@5 \\
            \hline
            \Checkmark & \fst{42.9} & \fst{75.3} \\
            \XSolidBrush &  42.8 & 74.1  \\
            \bottomrule
        \end{tblr}
    \end{subtable}
    
    \hfill
    
    \begin{subtable}[t]{0.485\linewidth}\centering
        \caption{Number of References}
        \label{tab:abl_ref}
        \begin{tblr}{width=\linewidth,colspec={@{}X[3,c]|X[1.5,c]X[1,c]},colsep=0pt,stretch=0.9pt}
            \toprule
            No. References & mAP@5 & R@5 \\
            \hline
            256 & \fst{43.1} & \snd{75.2} \\
            128 & \snd{42.9} & \fst{75.3} \\
            64 & 42.2 & 74.0 \\
            32 & 41.6 & 74.0 \\
            \bottomrule
        \end{tblr}
    \end{subtable}\hfill%
    \begin{subtable}[t]{0.485\linewidth}\centering
        \caption{Residual \& Initialization}
        \label{tab:abl_resinit}
        \begin{tblr}{width=\linewidth,colspec={@{}X[1.5,c]X[1.5,c]|X[1.5,c]X[1,c]},colsep=0pt,stretch=0}
            \toprule
            Residual & Init. $\mathbf{\Theta,R}$ & mAP@5 & R@5 \\
            \hline
            \Checkmark & \Checkmark & \fst{42.9} & \fst{75.3} \\
            \Checkmark & \XSolidBrush & \snd{41.9} & \snd{74.8} \\
            \XSolidBrush & \Checkmark & 41.8 & 74.1 \\
            \XSolidBrush & \XSolidBrush & 41.4  & 74.6 \\
            \bottomrule
        \end{tblr}
    \end{subtable}
    \vspace{-10pt}
\end{table}

We perform ablation studies over the proposed components. Unless otherwise specified, we use the same training recipe and hyperparameters as in the main experiments and modify only the component under study. We report mAP@5 on CIRCO Val and R@5 on CIRR Val.

\mypara{ASWP$^+$ Pooling} ASWP~\cite{omniret} has been shown to perform well in unified retrieval settings; however, in our locked-space CIR setup it underperforms the standard Latent Attention~\cite{lee2024nvembed} pooling by $0.7$ mAP@5 (\Tref{tab:abl_pool}). In contrast, our proposed ASWP$^+$ improves over both Latent Attention and ASWP, suggesting that combining global and distributional summaries is particularly beneficial when the target embedding space is fixed by a frozen document encoder. The gain is not from extra compute over ASWP: ASWP and ASWP$^+$ have the same pooling-head footprint in our implementation (27.6M parameters, 6.5 GFLOPs, 0.17ms latency on A10G), while Latent Attention uses 22.2M/5.6 GFLOPs/0.11ms and AvgPool is negligible (0M/0.02 GFLOPs/0.05ms).

\mypara{Visual Alignment} Adding the visual-alignment augmentation yields a small improvement on CIRCO ($+0.1$ mAP@5) and a larger gain on CIRR (+1.2 R@5) (\Tref{tab:abl_visalign}), consistent with observations in prior work~\cite{collm}.

\mypara{Number of References} Increasing the number of references $M$ consistently improves CIRCO mAP@5, but with diminishing returns (\Tref{tab:abl_ref}). This trend suggests that additional references help the model capture finer-grained distributional structure during pooling, although the benefit saturates beyond a moderate $M$. We adopt $M=128$ as a favorable accuracy--efficiency trade-off.

\mypara{Residual Branch and Initialization} Both the AvgPool residual branch and the document-informed initialization contribute to the gains of ASWP$^+$ (\Tref{tab:abl_resinit}). The residual branch improves performance by injecting a strong global signal, bringing the behavior closer to latent-attention pooling, while the document-informed initialization provides a better starting point for matching the frozen target distribution. Using both components yields the strongest results.

%% file: sec/5_conclusion.tex
\section{Conclusion and Discussions}
\label{sec:conclusion}

We studied how query vision capacity affects composed image retrieval when the document encoder and retrieval index are fixed.
Across multiple document-backbone scales and families, replacing the query vision encoder by a substantially smaller model causes only limited performance changes. This consistency also holds on PinPoint, evaluating both target retrieval and false-positive avoidance.
Against BGE-VL-B/L baselines retrained with the same MegaPairs data, frozen CLIP document encoders, and protocol, \modelName improves CIRCO mAP@5 by 7.2 points at both scales. With PE-Core-G documents, \modelName-T/G$^p$ reduces query FLOPs by more than $10\times$ while retaining 44.6 mAP@5 on CIRCO and 16.2 mAP@10 on PinPoint. ASWP$^+$ and document-informed initialization support this locked-space query mapping.

Because the retrieval geometry is defined by a frozen document space, performance is bounded by the chosen document encoder and upgrading it still requires re-encoding the corpus.
Methods that use auxiliary LLM or image-generation modules, finetune the document encoder, or adopt a different document space such as BLIP-2 can attain higher scores on some benchmarks, but they change the system being compared rather than isolate query-backbone scaling. In addition, our single-vector query representation and MegaPairs-only training may struggle under domain and language shift; smaller query backbones can miss logos and other fine-grained or long-tailed visual cues. The conditions for reducing query capacity without accuracy loss remain unresolved.

Future work could extend \modelName to late-interaction or multi-vector retrieval to better handle multi-object and spatially grounded instructions without sacrificing serving efficiency.
Another direction is improving robustness and adaptation to new domains via better instruction data and lightweight post-training under the locked-index constraint.

%% file: sec/X_supplementary.tex
\clearpage
\hypersetup{pageanchor=false}
\setcounter{page}{1}

\maketitlesupplementary

\noindent
We provide additional details and analyses for \modelName. We first describe the query encoder, evaluation benchmarks, and implementation (\Sref{sec:supp_query}, \Sref{sec:supp_benchmarks}, \Sref{sec:supp_impl}), then present ablations on training choices together with analyses of modality dependence, query-encoder finetuning, and query-side efficiency (\Sref{sec:supp_ablations}).

\section{Query Encoder Details}
\label{sec:supp_query}

\begin{figure}[ht]
    \centering
    \includegraphics[width=\linewidth]{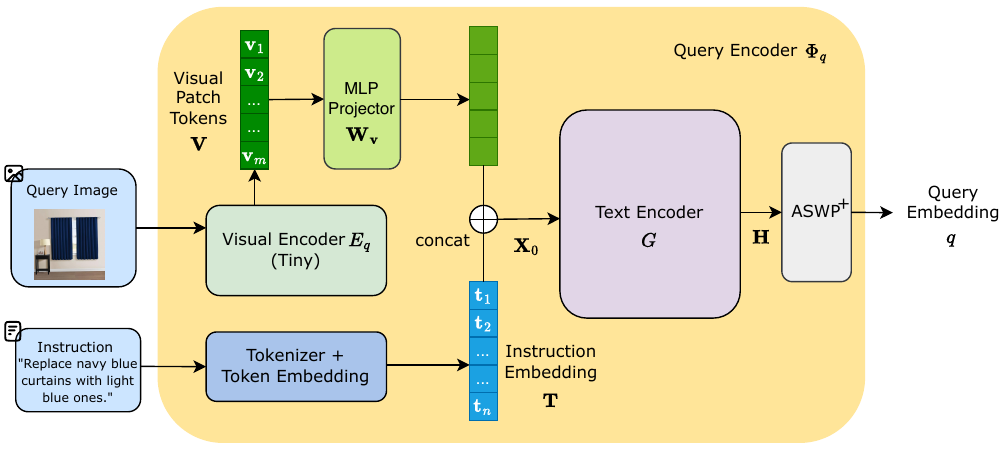}
    \caption{\textbf{\modelName Query Encoder Architecture $\Phi_q$.}  The query encoder follows a standard vision-language design: the reference image is encoded by a frozen vision backbone and projected into the text-encoder input space, where it is fused with instruction tokens. The resulting hidden states are pooled by ASWP$^+$ to produce a single query embedding $q$.}
    \label{fig:query_enc}
\end{figure}

\Fref{fig:query_enc} details the \modelName query encoder $\Phi_q$ (an expanded view of \Fref{fig:main-plot}). Following common vision--language architectures, we first project visual features into the input space of the text encoder and then perform multimodal fusion in the transformer. Specifically, the query vision encoder $E_q$ processes the reference image to produce patch tokens $\mathbf{V}$, while the instruction text is tokenized into $\mathbf{T}$. We concatenate these tokens to form the transformer input $\mathbf{X}_0$ as in \Eref{eq:token_concat}, and compute the fused hidden states $\mathbf{H}$ using the text encoder $G$ as in \Eref{eq:encode}. Finally, ASWP$^+$ aggregates $\mathbf{H}$ into a single query vector $q$ according to \Eref{eq:pool}. In our implementation, $E_q$ is frozen, while the LoRA adapters in $G$, the MLP projector, and ASWP$^+$ are trained.

\section{Evaluation Benchmarks and Metrics}
\label{sec:supp_benchmarks}

We follow each benchmark's official evaluation protocol, using validation splits for ablations and test splits for comparisons with prior work.

\mypara{CIRR}
CIRR~\cite{liu2021cirr} is an open-domain CIR dataset with real-life images and human-authored modification text. We report Recall@$K$ over the full gallery for $K=1,5,10$.

\mypara{CIRCO}
CIRCO~\cite{baldrati2023zeroshot} is an open-domain benchmark built from MS-COCO~\cite{lin2014microsoft} images and was the first CIR dataset to annotate multiple valid target images per query. We report mean Average Precision (mAP)@$K$ for $K=5,10,50$.

\mypara{FashionIQ}
FashionIQ~\cite{wu2021fashioniq} focuses on fine-grained fashion retrieval in three categories: Dress, Top\&Tee, and Shirt. We concatenate the two captions into a single instruction and report Recall@10 and Recall@50 averaged across categories.

\mypara{PinPoint}
PinPoint~\cite{rohan2026pinpoint} is a real-world benchmark with 7{,}635 queries and 329K relevance judgments across 23 categories. It provides multiple valid targets (9.1 per query on average), explicit hard negatives, six instruction paraphrases per query, and both single- and multi-image queries. To keep the query input consistent across all compared methods, we evaluate only single-image queries. We report mAP@10 and Negative Recall@10, the frequency of explicit negatives among the top ten results (lower is better).

\section{Additional Implementation Details}
\label{sec:supp_impl}

\mypara{Feature Caching and Vision Encoders}
We cache all frozen vision features to accelerate training. We precompute document embeddings once with the frozen document encoder $E_d$ and query-image token features with the frozen query vision encoder $E_q$. We reduce each query-image feature map to $K=16$ tokens via spatial average pooling, keeping the fusion sequence short while retaining spatial layout. We consider vision encoders from the PE-Core, PE-Lang~\cite{bolya2025PerceptionEncoder}, and SigLIP2~\cite{tschannen2025siglip2} families.

\mypara{Text Encoder $G$} Unless otherwise specified, we use ModernBERT-L~\cite{warner2025smarter} (28 layers, 1024-d, 16 heads) with alternating local (window=128) and global attention every 3 layers, GeGLU FFN, and FlashAttention-2 with packed sequences. The encoder is adapted with LoRA ($r{=}128$, $\alpha{=}256$, dropout $0.05$) on all linear layers; the token embedding is frozen. We use rank 128 as a fixed adaptation budget rather than tuning it per benchmark.

\mypara{Visual Projector} We use the standard PE-style 2-layer MLP (Linear $\rightarrow$ GELU $\rightarrow$ Linear) to map the $K=16$ pooled visual tokens into the input space of text encoder $G$, with dropout $p{=}0.1$.

\mypara{ASWP$^+$}
Following ASWP~\cite{omniret}, we use the straight-through maximum (STM) estimator in the SWP layer. We set the number of reference points to $M=128$ and the number of projections $P$ to the document embedding dimension. For the document-informed initialization in Algorithm~\ref{alg:doc_init}, we set the sample size to $S=200{,}000$ and the tail quantile to $\rho=10^{-3}$.

\mypara{Negatives and Visual Alignment}
Each query sees in-batch negatives gathered across all GPUs, with false-positive masking by document ID, together with five hard negatives per query provided by MegaPairs. We also use the query image embedding itself as an additional negative. For visual-alignment augmentation, we set the reference and target images equal and sample the instruction from a fixed template for 5\% of training samples, selected uniformly at random; the self-image negative is omitted for these samples.

\mypara{Optimization and Hardware}
We use AdamW~\cite{loshchilov2017decoupled} ($\beta_1{=}0.9$, $\beta_2{=}0.98$, $\epsilon{=}10^{-6}$) without weight decay. The learning rate is $10^{-3}$ for new modules (the visual projector and ASWP$^+$), $10^{-4}$ for LoRA adapters and encoder norms, and $10^{-4}$ for SWP reference/projection parameters. We use cosine decay with 2{,}000 warmup steps over 27{,}000 total steps and $lr_{\min}=10^{-5}$. The batch size is $1{,}536$ per GPU, corresponding to a global batch size of $12{,}288$ on eight A100-40G GPUs.

\mypara{Loss Hyperparameters}
Unless otherwise specified, we fix the softmax temperature to $\tau=0.02$ and set the hardness weight to $\alpha=9.0$ for all experiments.

\section{Additional Ablation Studies}
\label{sec:supp_ablations}

This section provides additional analysis of training choices and proposed components.
We first study batch size (\Sref{sec:abl_bs}), hardness-aware negative weighting (\Sref{sec:abl_loss}), ASWP$^+$ document-informed initialization under different amounts of training data (\Sref{sec:abl_init}), and text-encoder capacity (\Sref{sec:abl_textenc}). We then test whether reducing the query vision encoder changes its dependence on the image and text modalities, whether task-specific query-backbone finetuning is beneficial, and how much query-side computation is saved.
Unless otherwise noted, results are reported on CIRCO validation (mAP@5), CIRR validation (R@5), and the official FashionIQ test split (R@10).

\begin{table}[t]
    \centering
    \caption{\textbf{Effect of Training Batch Size.} Reducing the global batch size from 12{,}288 to 2{,}048 leads to a modest drop in retrieval performance, while further reducing it to 1{,}024 causes a substantial degradation. [Key: \fst{Best}, \snd{Second best} scores]}
    \label{tab:abl_bs}
    \footnotesize
    \begin{tblr}{colspec={@{}ccc}}
        \toprule
        Batch Size & mAP@5 & R@5 \\
        \hline
        12,288  & \fst{42.9} & \fst{75.3} \\
        8,192 & \snd{42.7}	& 74.5 \\
        4,096 &	\fst{42.9}	& \snd{74.9} \\
        2,048 & 42.4	& \snd{74.9} \\
        1,024 & 38.0    &	73.3 \\
        \bottomrule
    \end{tblr}
\end{table}

\begin{table}[t]
    \centering
    \caption{\textbf{Effect of Hard-Negative Weighting.} Removing HN weighting reduces \Eref{eq:loss} to the standard InfoNCE objective and leads to a clear drop in CIRCO accuracy. [Key: \fst{Best}, \snd{Second best}.]}
    \label{tab:abl_loss}
    \footnotesize
    \begin{tblr}{colspec={@{}ccc}}
        \toprule
        HN Weighting & mAP@5 & R@5 \\
        \hline
        \Checkmark  & \fst{42.9} & 75.3 \\
        \XSolid & 40.0 & \fst{75.4} \\
        \bottomrule
    \end{tblr}
\end{table}

\begin{figure*}[t!]
    \centering
    \includegraphics[width=0.32\linewidth]{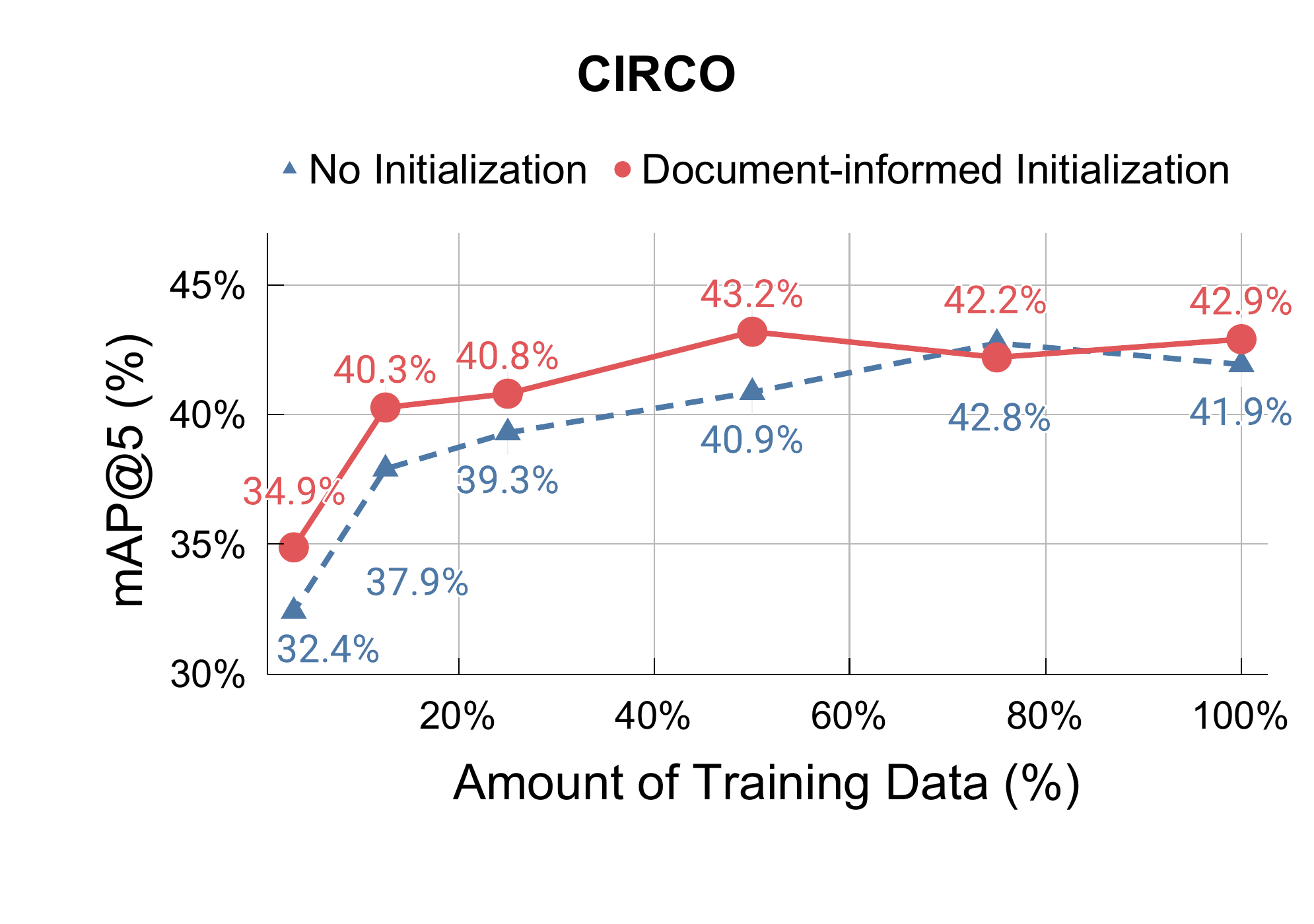}
    \includegraphics[width=0.32\linewidth]{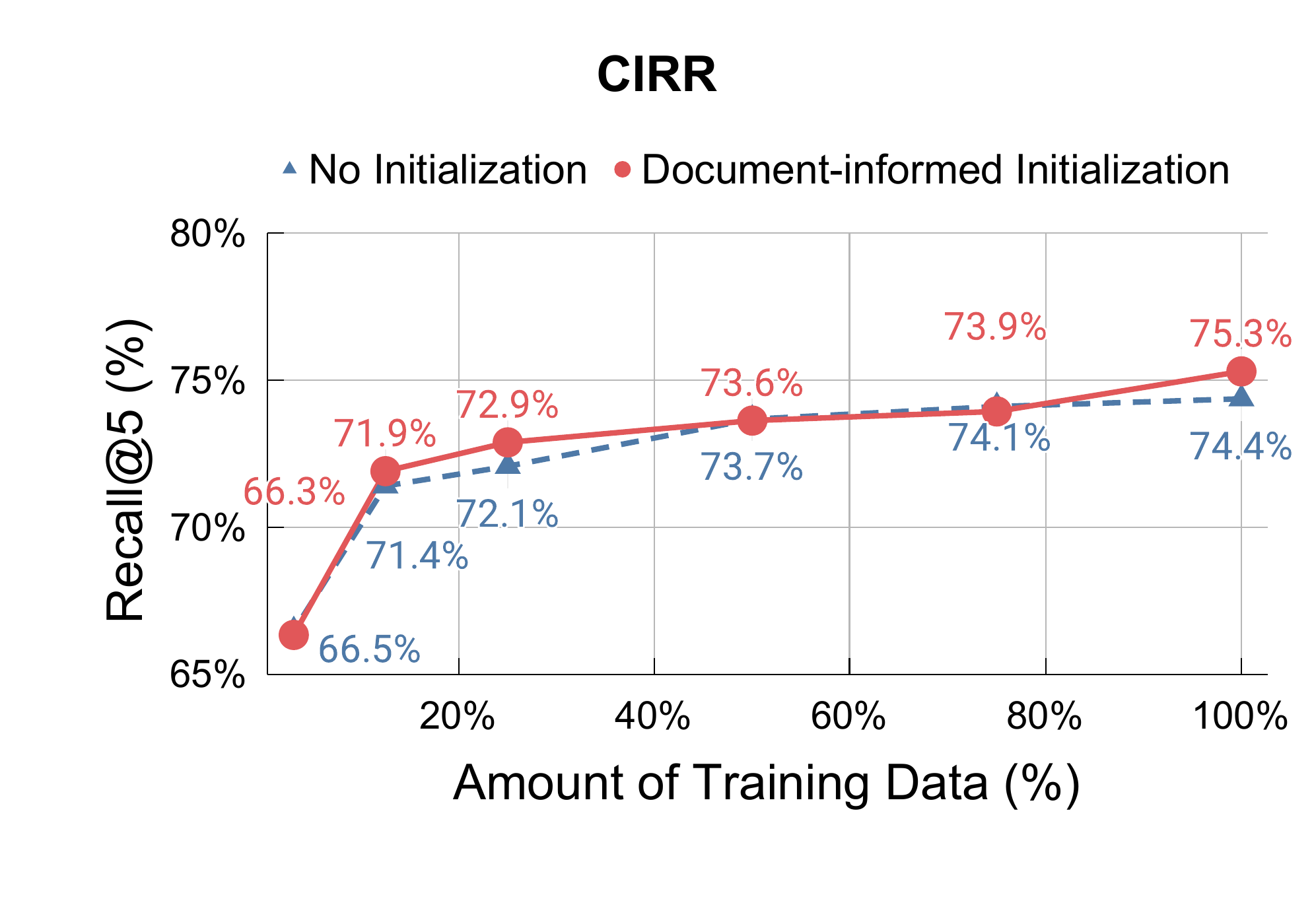}
    \includegraphics[width=0.32\linewidth]{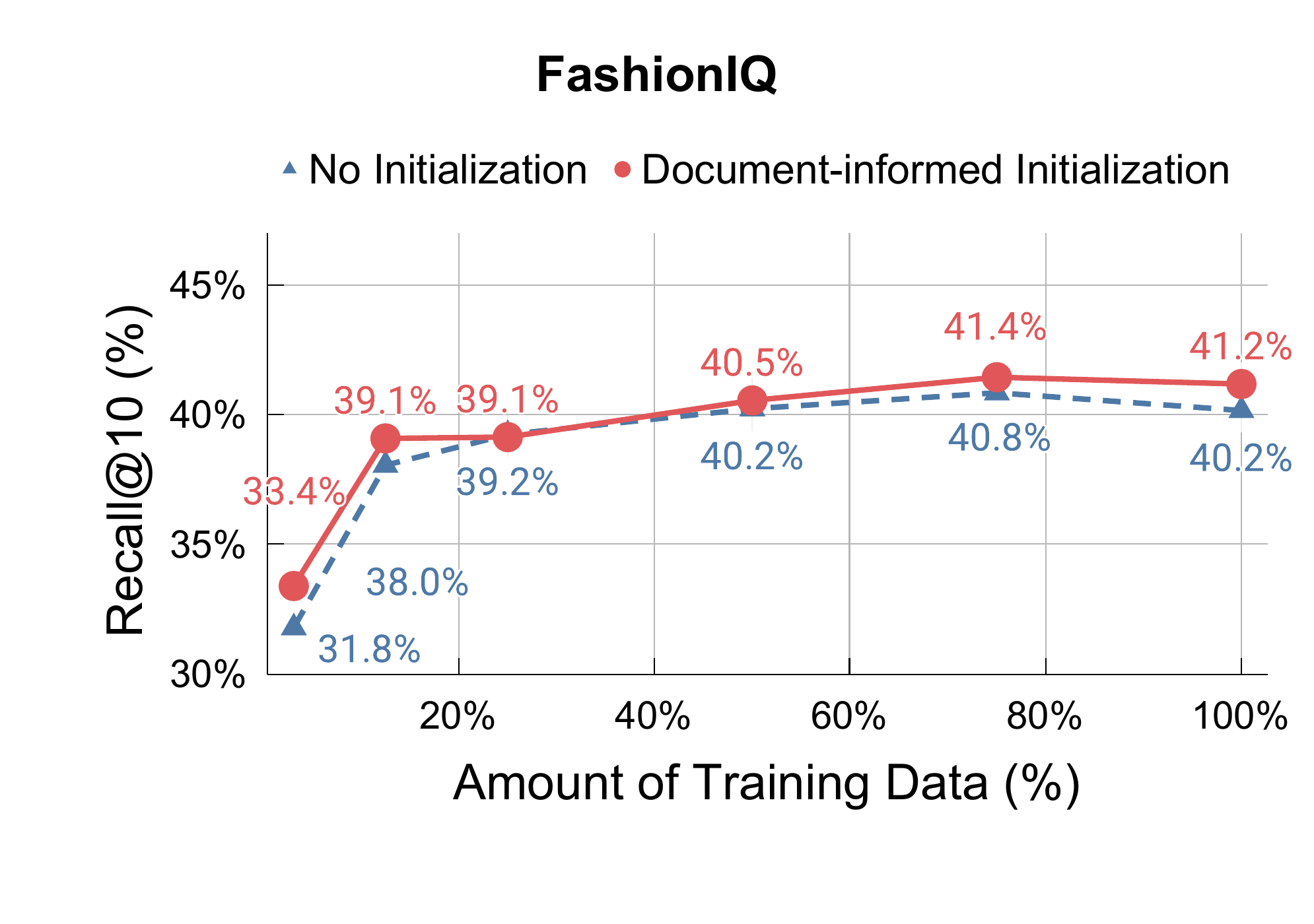}
    \vspace{-10pt}
    \caption{\textbf{Effect of Document-Informed Initialization under Different Training Set Sizes.} Initialization consistently improves performance, with the largest gains in the low-data regime across CIRCO, CIRR, and FashionIQ.}
    \label{fig:aswp_init_data}
\end{figure*}

\subsection{Batch Size}
\label{sec:abl_bs}

A practical advantage of caching frozen visual features is that it enables substantially larger batch sizes during training.
In contrast to prior work that typically trains with batches up to 2{,}048 due to the cost of end-to-end vision backbones~\cite{zhou2024megapairs,zhang2024magiclens}, our default setting uses a global batch size of 12{,}288 samples per iteration.

\Tref{tab:abl_bs} shows that reducing the batch size from $12,288$ to 8{,}192 or 4{,}096 results in only minor changes in performance, and a batch size of 2{,}048 remains competitive.
However, further reducing the batch size to 1{,}024 leads to a substantial drop.
For smaller batch sizes, we increase the training length to 50{,}000 iterations to partially compensate for the reduced batch size.

\subsection{Hard Negative Weighting}
\label{sec:abl_loss}
\Tref{tab:abl_loss} evaluates the effect of hard-negative (HN) weighting in \Eref{eq:hardness}. Disabling HN weighting (i.e., using $\tilde{\ell}_{ij}=\ell_{ij}$) reduces CIRCO performance substantially (42.9 $\rightarrow$ 40.0 mAP@5), indicating that emphasizing harder negatives is important for learning robust query compositions in the locked-space setting. In contrast, CIRR is essentially unchanged (75.3 vs. 75.4 R@5), which may reflect differences between CIRCO's multi-ground-truth evaluation and CIRR's more constrained single-target setting.

\subsection{Document-informed Initialization vs.\ Training Set Size}
\label{sec:abl_init}
We study the impact of the proposed document-informed initialization in ASWP$^+$ under varying amounts of training data. For each training-data fraction, we randomly sample a subset of the training set while keeping the total number of training steps fixed. This controls for total optimization budget, so the comparison isolates the effect of training-data quantity rather than longer training. \Fref{fig:aswp_init_data} shows that initialization provides the largest gains in the low-data regime: when using less than $60\%$ of the full training set, it improves performance by up to $\sim$2 points across CIRCO, CIRR, and FashionIQ. As the training set grows, the gap narrows, suggesting that the initialization mainly helps by providing a strong prior over the locked target distribution and stabilizing early optimization when supervision is limited.

\begin{table}[t]
    \centering
    \caption{\textbf{Effect of Text Encoder Choice.} We fix PE-Lang-G (query) and PE-Core-G (document) and vary only the text encoder. ModernBERT-L (our default) performs best, outperforming larger T5-Gemma2 variants. Parameter counts are reported for the text encoder only. [Key: \fst{Best}, \snd{Second best}.]}
    \label{tab:abl_textenc}
    \footnotesize
    \begin{tblr}{colspec={@{}lc|ccc}}
        \toprule
        \SetCell[r=2]{l} Text Encoder & \SetCell[r=2]{c}  \#Params & CIRCO & CIRR & FIQ \\
        & & mAP@5 & R@5 & R@10\\
        \midrule
        ModernBERT-B & 149M & 42.0 &	73.4 & 39.7 \\
        ModernBERT-L & 395M & \fst{42.9} & \fst{75.3} & \fst{41.2} \\
        \midrule
        T5-Gemma2-S & 268M & 41.8 & 73.0 &	39.5 \\
        T5-Gemma2-M	& 1B & 41.6 &	74.0 &	\snd{40.3} \\
        T5-Gemma2-L	& 3.9B & \snd{42.8} &	\snd{74.7} &	40.0 \\
        \bottomrule
    \end{tblr}
\end{table}

\subsection{Different Text Encoders}
\label{sec:abl_textenc}

Although the choice of text encoder is not the primary focus of this work, we include this ablation for completeness. In \Tref{tab:abl_textenc}, we fix the vision backbones to PE-Lang-G (query) and PE-Core-G (document) and vary only the text encoder, considering ModernBERT~\cite{warner2025smarter} and T5-Gemma2~\cite{zhang2025encoder}. Overall, performance varies only mildly with text-encoder capacity. ModernBERT-L yields the best results across all three benchmarks, while scaling T5-Gemma2 from S to L provides only modest gains and does not surpass ModernBERT-L. Notably, the largest model (T5-Gemma2-L) underperforms ModernBERT-L despite having more parameters, suggesting that very large text encoders are not necessary for strong locked-space CIR performance under our design.

\subsection{Modality Bias Analysis}

To test whether a smaller query vision encoder preserves performance by ignoring visual information, \Tref{tab:supp-modality} follows CASE~\cite{caselasco} and perturbs the image and text components while keeping the PE-Core-G document space fixed. With the complete image-text query, PE-Core-T closely matches PE-Lang-G on CIRCO (42.9 versus 42.5 mAP@5) and CIRR (74.9 versus 74.8 R@5), with a larger 2.9-point gap on FashionIQ. Both encoders degrade substantially when either modality is removed or when the reference is replaced by a random image. Although the relative drops under text-only and random-image queries are slightly smaller for PE-Core-T, its image-only losses remain 74.1-96.3\%. Thus, reducing the query vision backbone does not eliminate its use of the reference image; both modalities remain necessary.

\begin{table}[t]
\centering
\caption{\textbf{Dependence on Query Modalities.} Following CASE~\cite{caselasco}, we fix PE-Core-G as the document encoder and compare PE-Lang-G and PE-Core-T query vision encoders on the CIRCO and CIRR validation sets and the FashionIQ test set. \emph{Image + Text} is the standard composed query; its PE-Lang-G and PE-Core-T scores are the corresponding three-run means from \Tref{tab:enc-doc} and \Tref{tab:enc-query}, respectively; \emph{Text} and \emph{Image} remove one modality, and \emph{Rand.\ Image + Text} replaces the reference with a random image. $\Downarrow$ (\%) is the relative score decrease from the corresponding Image + Text setting (lower is better); CIRCO, CIRR, and FashionIQ use mAP@5, recall at 5, and recall at 10, respectively. Image-only queries produce the largest losses (72.7-96.3\%), while replacing the reference image reduces scores by 20.5-46.6\%, confirming that both the reference image and modification text are necessary.}
\label{tab:supp-modality}

\scriptsize
\resizebox{\linewidth}{!}{
\begin{tblr}{width=1.1\linewidth,
  colspec = {@{}X[1.8,l]|X[2.5,c]|*{2}{X[1,c]}|*{2}{X[1,c]}|*{2}{X[1,c]}},
  colsep=0pt,rowsep=1.0pt
}
\toprule
\SetCell[r=2]{l} Query Encoder
  & \SetCell[r=2]{c} Query
  &\SetCell[c=2]{c} CIRCO (mAP)
  &
  & \SetCell[c=2]{c} CIRR (R)
  & 
  & \SetCell[c=2]{c} FashionIQ (R) &  \\
\midrule
  & & @5 & $\Downarrow (\%)$ & @5 & $\Downarrow (\%)$ & @10 & $\Downarrow (\%)$ \\
\midrule
\SetCell[r=4]{c}PE-Lang-G & Image + Text & 42.5 & 0.0 & 74.8 & 0.0 & 41.4 & 0.0 \\
 & Text & 37.0 & 12.9 & 58.7 & 21.5 & 29.1 & 29.7 \\
 & Rand. Image + Text & 31.3 & 26.4 & 43.5 & 41.8 & 22.1 & 46.6 \\
 & Image & 2.8 & 93.4 & 20.4 & 72.7 & 5.7 & 86.2 \\
\midrule
\SetCell[r=4]{c}PE-Core-T & Image + Text & 42.9 & 0.0 & 74.9 & 0.0 & 38.5 & 0.0 \\
 & Text & 38.2 & 11.0 & 61.7 & 17.6 & 29.1 & 24.4 \\
 & Rand. Image + Text & 34.1 & 20.5 & 47.2 & 37.0 & 23.0 & 40.3 \\
 & Image & 1.6 & 96.3 & 19.4 & 74.1 & 3.7 & 90.4 \\
\bottomrule
\end{tblr}}
\end{table}

\subsection{Finetuning Query Vision Encoder}
\Tref{tab:supp-ft-query} tests whether downstream finetuning of the query vision encoder improves the frozen-backbone results. The effect is inconsistent across document spaces and benchmarks: finetuning CLIP-B with CLIP-B documents improves CIRCO mAP@5 from 26.3 to 31.5 but reduces CIRR R@5 from 64.1 to 62.5, whereas finetuning CLIP-L with CLIP-L documents reduces CIRCO mAP@5 from 32.0 to 30.4. The CLIP-G document-space results similarly show only small mixed changes. We therefore keep the query vision encoders frozen; importantly, the consistency across query sizes in \Tref{tab:cir-main} does not depend on task-specific vision-backbone finetuning.

\begin{table}[t]
\centering
\caption{\textbf{Effect of Finetuning the Query Vision Encoder.} We report test-set CIRCO mean average precision at rank $K$ (mAP@$K$), CIRR and FashionIQ recall at rank $K$ (R@$K$), and PinPoint mAP@10 and negative recall at 10 (NegR@10; lower is better). Query and Document identify the query-image and frozen document vision encoders, respectively; $\dag$ marks a finetuned query encoder, and \fst{bold} values indicate the better result within each frozen/finetuned pair. Finetuning gives mixed changes: for CLIP-B/CLIP-B it raises CIRCO mAP@5 from 26.3 to 31.5 but lowers CIRR R@5 from 64.1 to 62.5, while for CLIP-L/CLIP-L it lowers CIRCO mAP@5 from 32.0 to 30.4. Thus, query-backbone finetuning provides no consistent zero-shot gain.}
\label{tab:supp-ft-query}

\scriptsize
\resizebox{\linewidth}{!}{
\begin{tblr}{width=1.1\linewidth,
  colspec = {@{}X[1.7,l]|X[1.3,c]|*{2}{X[1,c]}|*{2}{X[1,c]}|*{2}{X[1,c]}|*{2}{X[1,c]}},
  colsep=0pt,rowsep=1.0pt%
}
\toprule
  \SetCell[c=2]{c} Vision Encoder
  & 
  &\SetCell[c=2]{c} CIRCO (mAP)
  &
  & \SetCell[c=2]{c} CIRR (R)
  & 
  & \SetCell[c=2]{c} FashionIQ (R)
  &
  & \SetCell[c=2]{c} PinPoint @ 10 \\
\midrule
  Query  & Document & @5 & @10 & @1 & @5 & @10 & @50 & mAP & NegR$\downarrow$ \\
\midrule
CLIP-B & \SetCell[r=4]{c}CLIP-B & 26.3 &	26.9 &	31.0 &	\fst{64.1} &	\fst{25.5} &	\fst{46.9} &	9.4 &	\fst{8.1} \\
\ft{CLIP-B} &  & \fst{31.5}	& \fst{33.3} &	\fst{31.1} &	62.5 &	24.9 &	45.9 &	\fst{9.6}	& 8.4 \\
\midrule
PE-Core-T &  & 26.4	& \fst{27.4} &	\fst{31.3} &	64.0 &	25.2 &	\fst{47.2} &	\fst{9.7} &	8.5 \\
\ft{PE-Core-T} &  & \fst{26.8} &	\fst{27.4} &	31.1 &	\fst{64.6} &	\fst{25.7} &	46.9 &	9.4 &	\fst{8.1} \\
\midrule
CLIP-L & \SetCell[r=6]{c}CLIP-L & \fst{32.0}	& \fst{33.6} & 	\fst{30.6} &	\fst{62.5} &	\fst{31.1} &	\fst{52.2} &	12.8 &	\fst{9.0} \\
\ft{CLIP-L} &  & 30.4 &	31.8 &	29.7 &	61.4 &	\fst{31.1} &	51.4 &	\fst{12.9} &	9.6 \\
\midrule
CLIP-B &  & \fst{32.5}  & \fst{34.1}  & \fst{32.1} & \fst{64.5} & \fst{30.1} & \fst{51.7} & \fst{12.2} & \fst{8.9} \\
\ft{CLIP-B} &  & 31.5 & 33.3 & 31.1 & 62.5 & 29.0 & 49.8 & 12.0 & 9.0 \\
\midrule
PE-Core-T &  & \fst{32.8} & \fst{33.9} & \fst{32.8} & \fst{64.3} & \fst{29.8} & \fst{51.7} & 12.4 & 9.1 \\
\ft{PE-Core-T} &  & 31.8 & 33.4 & 31.6 & 64.0 & 29.4 & 50.8 & \fst{12.5} & \fst{9.0} \\
\midrule
CLIP-B & \SetCell[r=4]{c}CLIP-G & \fst{38.4} & \fst{39.9} & \fst{38.4} & \fst{71.0} & \fst{37.4} & \fst{59.4} & \fst{14.8} & \fst{8.5} \\
\ft{CLIP-B} &  & 36.8 & 38.0 & 35.9 & 68.6 & 36.5 & 58.4 & 14.3 & 8.6 \\
\midrule
PE-Core-T &  & \fst{38.9} & \fst{40.2} & 37.8 & 69.7 & 37.7 & 59.4 & \fst{14.7} & \fst{8.5} \\
\ft{PE-Core-T} &  & 38.3 & 39.2 & \fst{37.9} & \fst{70.3} & \fst{37.8} & \fst{60.0} & 14.6 & 8.6 \\
\bottomrule
\end{tblr}}
\end{table}

\subsection{End-to-End Query-Encoder Efficiency}

\Tref{tab:supp-efficiency} measures the complete online query encoder, rather than only its vision backbone. In each row, Query identifies the vision backbone within an otherwise fixed query pipeline; the reported query-side memory, latency, and FLOPs include the vision backbone, visual projector, ModernBERT-L fusion encoder, and ASWP$^+$ pooling/projection. With the frozen CLIP-G document space, replacing the CLIP-G query vision backbone by PE-Core-T reduces end-to-end query memory from 9.08 to 1.68 GB (81.5\%), latency from 87.83 to 44.43 ms (49.4\%), and compute from 996.95 to 38.82 GFLOPs (96.1\%). Over the same comparison, CIRCO mAP@5 changes from 38.1 to 38.9 and PinPoint mAP@10 from 15.4 to 14.7. All measurements use a complete image--text query, batch size 1, and bfloat16 on one NVIDIA A10G, averaged over 100 runs after 10 warm-up iterations; document encoding remains an offline cost. Lower FLOPs do not necessarily imply lower latency: with CLIP-G documents, CLIP-B queries are faster than PE-Core-T (38.72 versus 44.43 ms), and with CLIP-B documents, PE-Core-T increases latency by 14.5\%.

\makeatletter
\setlength{\@fptop}{0pt}
\makeatother
\begin{table}[t!]
\centering
\caption{\textbf{End-to-End Query-Side Efficiency from Asymmetric Vision Encoders.} Query and Doc identify the vision backbones, but the Query costs cover the complete online query encoder: vision backbone, visual projector, ModernBERT-L fusion encoder, and ASWP$^+$ pooling/projection. We report peak GPU memory (GB), per-query latency (ms), and compute (GFLOPs) on one NVIDIA A10G using batch size 1 and bfloat16 precision, averaged over 100 runs after 10 warm-up runs; Doc costs are measured separately and paid offline. Parenthesized values give the percentage change from the matched query/document baseline for each document encoder (\inc{green}: reduction; \dec{red}: increase). With CLIP-G documents, replacing the CLIP-G query backbone by PE-Core-T reduces end-to-end online memory by 81.5\%, latency by 49.4\%, and compute by 96.1\%, while retaining 38.9 CIRCO mAP@5.}
\label{tab:supp-efficiency}

\scriptsize
\resizebox{\linewidth}{!}{
\begin{tblr}{width=1.1\linewidth,
  colspec = {@{}X[1.3,l]|X[1,c]*{3}{|X[1.5,c]X[1,c]}},
  colsep=0pt,rowsep=1.0pt
}
\toprule
  \SetCell[c=2]{c} Vision Backbone
  & 
  &\SetCell[c=2]{c} Memory (GB)
  &
  & \SetCell[c=2]{c} Time (ms)
  & 
  & \SetCell[c=2]{c} GFLOPs
  & \\
\midrule
  Query  & Doc & Query  & Doc & Query  & Doc & Query  & Doc \\
\midrule
CLIP-B & \SetCell[r=2]{c}CLIP-B & 2.01 &	0.37 &	38.81	& 8.93 &	38.27 &	8.82 \\
PE-Core-T &  & 1.68 \inc{(-16.4\%)} &	0.37 &	44.43 \dec{(+14.5\%)} &	8.93 &	38.82 \dec{(+1.4\%)}	& 8.82  \\
\midrule
CLIP-L & \SetCell[r=3]{c}CLIP-L & 2.89 &	1.24 &	46.55 &	16.76 &	191.48 &	162.02\\
CLIP-B &  & 2.01 \inc{(-30.3\%)} &	1.24 & 38.73 \inc{(-16.8\%)} &	16.76 &	38.27 \inc{(-80.0\%)} &	162.02 \\
PE-Core-T &  & 1.68 \inc{(-41.6\%)}	& 1.24 & 44.43 \inc{(-4.6\%)} &	16.76 &	38.82 \inc{(-79.7\%)} &	162.02 \\
\midrule
CLIP-G & \SetCell[r=3]{c}CLIP-G & 9.08	 & 7.43 &	87.83 &	57.89 &	996.95 &	967.49 \\ 
CLIP-B & & 2.03 \inc{(-77.6\%)} &	7.43 &	38.72 \inc{(-55.9\%)} &	57.89 &	38.27 \inc{(-96.2\%)} &	967.49  \\
PE-Core-T & & 1.68 \inc{(-81.5\%)}	& 7.43	& 44.43 \inc{(-49.4\%)}	& 57.89	& 38.82 \inc{(-96.1\%)} &	967.49 \\
\bottomrule
\end{tblr}}
\end{table}